\documentclass[letterpaper]{article} 
\usepackage{aaai2027}  
\usepackage[hyphens]{url}  
\usepackage{graphicx} 
\usepackage{natbib}  
\usepackage{caption} 
\usepackage{algorithm}
\usepackage{algorithmic}

\usepackage{amsmath}
\usepackage{amssymb}
\usepackage{booktabs}
\usepackage[final,stretch=35,shrink=35]{microtype}
\title{Self-Authenticating Diffusion Watermarking\\
       for Provenance Verification and Tamper Localization}
\author{
    Xiaoxi Kong\textsuperscript{\rm 1}\equalcontrib\corresponding,
    Jiajie Wu\textsuperscript{\rm 1}\equalcontrib,
    Qi Chang\textsuperscript{\rm 1}\corresponding,
    Bin Li\textsuperscript{\rm 1}\thanks{Project leader.}
}
\affiliations{
    \textsuperscript{\rm 1}The Guangdong Provincial Key Laboratory of Intelligent Information Processing, the Shenzhen Key Laboratory of Media Security, and the SZU-AFS Joint Innovation Center for AI Technology, Shenzhen University, China\\
    xiaoxikong25@gmail.com, wujiajie2024@mails.szu.edu.cn, qichang@szu.edu.cn, libin@szu.edu.cn
}

\begin{document}
\microtypesetup{activate=false}

\maketitle

\begin{abstract}
Diffusion watermarks enable robust provenance verification for AI-generated images. However, this desirable robustness can also create attribution ambiguity: a maliciously edited image may remain linked to its original source, causing provenance evidence to be mistaken for evidence of content integrity.
A watermark payload is embedded by retaining or swapping pairs of initial latent values, preserving the latent value multiset and empirical marginal distribution. During decoding, inverted latent pairs are aggregated according to their signal margins to recover a provisional payload. Rather than using a separate localization watermark, we reuse the decoded payload to reconstruct an authenticated latent reference for the suspected image. Sign mismatches with this reference provide training-free tampering evidence, while the resulting tampering map suppresses corrupted latent pairs during a second decoding pass.
Experiments on diffusion and flow matching generators demonstrate that our method improves watermark recovery with preserving generation quality, and additionally enables accurate tamper localization.

\end{abstract}


\section{Introduction}
\begin{figure}[t]
    \centering
    \includegraphics[width=0.45\textwidth]{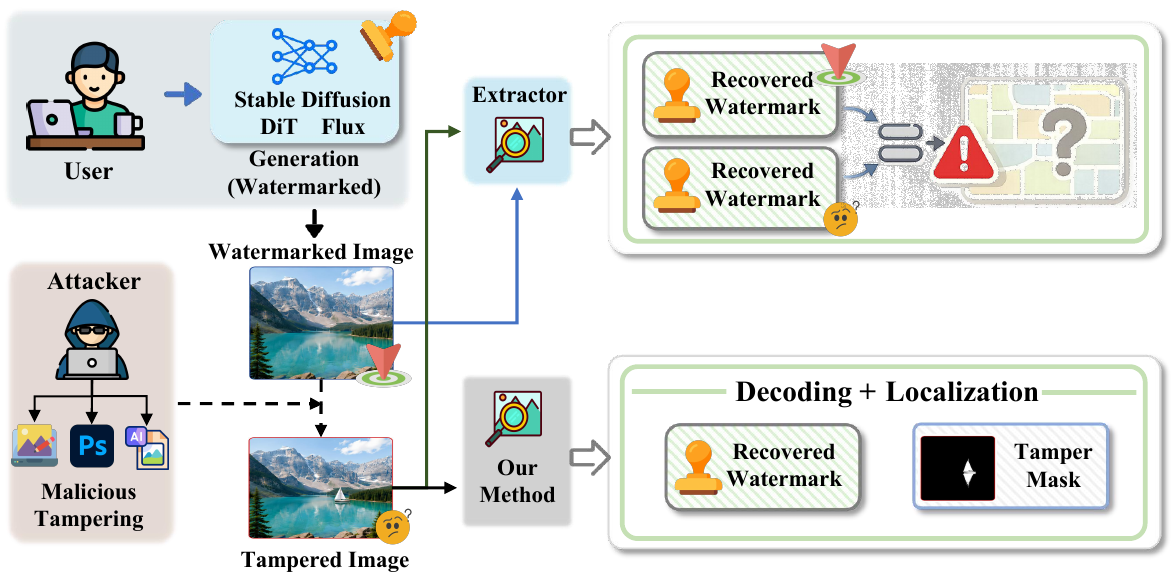}
    \caption{
    A comparison between conventional watermark decoding and our self-authenticating watermarking approach. Unlike methods that merely detect watermarks, our framework localizes tampering and enables watermark recovery.
    }
    \label{fig:teaser}
\end{figure}

Text-to-image diffusion and flow matching models have substantially lowered the barrier to producing realistic visual content~\cite{rombach2022latent,blackforestlabs2025fluxkontext}. 
Once generated images are released into open environments, they may undergo various manipulations. 
Image-editing systems can modify visual attributes and semantic content while maintaining strong consistency with surrounding regions~\cite{ju2024brushnet,zhou2025fireedit,jia2026uncovering}. 
Consequently, establishing generation provenance alone is no longer sufficient.
As illustrated in Figure~\ref{fig:teaser}, trustworthy generated content requires both provenance evidence linking an image to an authenticated generation record and integrity evidence identifying regions modified after generation.

Digital watermarking has been studied for source authentication of AI-generated images~\cite{fernandez2023stablesignature,yang2024gaussianshading,zhang2026msat}. Watermarks are designed to remain detectable after common distortions~\cite{yang2025t2smark,gunn2025undetectable,hu2026spherical,luo2026grow,chang2026maxmark}. Robust watermark detection supports provenance tracing but does not guarantee content integrity. An attacker can replace a face, object, or logo while preserving enough watermark evidence for the edited image to remain attributable to its original source. The verifier can therefore confirm the source but cannot determine which regions remain authentic and which were modified after generation. We call this mismatch the \emph{provenance--integrity gap}.

\microtypesetup{activate=true}
\looseness=-1
Passive forensic methods infer manipulation from visual artifacts or learned forensic cues~\cite{guillaro2023trufor,yu2024diffforensics}, without access to an authenticated generation state. Recent proactive and hybrid watermarking methods combine provenance verification and tamper localization through designs, including separate localization signals or learned localization modules~\cite{zhang2024editguard,Jiang2025ProactiveDD,yang2025stableguard,zhang2025omniguard,gan2026genptw}. 
{Recent work~\cite{wu2026all} has also explored unified forensic capabilities, jointly addressing deepfake detection, facial tampering localization, and source tracing through a landmark–identity watermark.}
We instead investigate whether the same key-reconstructable generation state can support provenance verification while serving as an image-specific reference for tamper localization. We use this reference for training-free localization, optionally refining the resulting cues with a learned module.

\looseness=-1
We revisit diffusion watermarking as a self-authentication problem for generated images. A disseminated image may retain valid watermark evidence after local editing, so provenance evidence alone does not establish content integrity. We therefore aim to determine whether an image is consistent with a supplied authenticated generation record and localize regions that deviate from it. 
To this end, we use an authenticated latent reference to couple provenance verification with tamper localization, and feed the predicted tamper mask back into watermark decoding to suppress corrupted latent evidence.
Specifically, we embed a watermark into the diffusion initial latent variable.
During watermark decoding, weighted pair difference decoding aggregates the pairwise differences measured from the inverted latent variable to recover a first-pass payload.
By comparing the inverted latent variable with this authenticated reference, it identifies regions inconsistent with the authenticated generation state, and then uses the predicted tampering map to suppress corrupted latent evidence during rectified decoding, thereby enabling joint watermark verification and tamper localization.

\looseness=-1
Our contributions are summarized as follows. First, we introduce a value-preserving watermark embedding scheme using selected carrier pairs. The retain-or-swap operation preserves the latent value multiset and empirical marginal distribution while supporting payload embedding and authenticated latent reference reconstruction.
Second, we develop weighted pair difference decoding and  tamper localization using the same carrier pairs. The provisional payload reconstructs the authenticated latent reference, and sign mismatch masks provide tampering evidence without a separate localization watermark. An optional trainable refinement branch reduces diffusion inversion errors.
Third, we introduce tamper-aware rectified decoding, which uses the predicted tampering map to downweight selected carrier pairs that overlap manipulated regions. This feedback suppresses corrupted evidence and improves the final watermark estimate. Experiments demonstrate generation quality comparable to the unwatermarked baseline, strong watermark detection and payload recovery, accurate tamper localization, and improved watermark extraction after local editing.

\section{Related Work}
\subsection{Diffusion Image Watermarking}
\looseness=-1
Diffusion image watermarking can be categorized by embedding after synthesis or during generation.
\textbf{Post-processing watermarks} modify the synthesized image. Classical methods embed signals in wavelet and cosine-transform coefficients~\cite{alhaj2007combined}, while learning-based approaches improve robustness through learned representations and simulated distortions~\cite{tancik2020stegastamp,lu2025vine}.
\textbf{In-processing watermarks} are grouped by their carriers during generation. Watermarks embedded in the variational autoencoder (VAE) decoder encode provenance either by fine-tuning or modulating decoder weights~\cite{fernandez2023stablesignature,fei2025iccv-scalable,fares2026molm,kim2024wouaf}, or by injecting watermark features into intermediate decoder representations~\cite{rezaei2024lawa}. Denoising network methods internalize the watermark through adaptation of the noise predictor, often with parameter-efficient tuning~\cite{feng2024aqualora,slim_tcsvt_2026,Cao_2026_ICASSP}. Latent-space methods encode spectral structures~\cite{wen2023treerings,semantic_iccv_2025}, or preserve the Gaussian prior through distribution-aware designs that improve image diversity, watermark robustness and capacity~\cite{yang2024gaussianshading,yang2025t2smark,li2025gaussmarker,chang2026maxmark}. Trajectory-based methods progressively introduce watermark guidance along denoising~\cite{luo2026grow}. 
Despite these differences, these methods provide image-level watermark recovery, or user attribution. They identify an image's source rather than determining which regions still match the authenticated generation state after tampering. Our method addresses this complementary objective through a key-reconstructable latent reference.

\subsection{Passive Image Forgery Localization}
Passive forgery localization identifies manipulated regions from inconsistencies in the observed image. Early methods~\cite{wu2019mantranet,kwon2021catnet} rely on handcrafted or learned forensic traces. Subsequent methods~\cite{chen2021mvss,li2024unionformer} improve robustness through multi-view evidence. TruFor~\cite{guillaro2023trufor} introduces learned noise fingerprints and confidence estimation, while DiffForensics~\cite{yu2024diffforensics} leverages diffusion-denoising pretraining to learn transferable forensic representations.
Recent method~\cite{zhang2026detecting} increasingly targets AI-generated and open-world manipulations using foundation-model priors. OpenSDI~\cite{wang2025opensdi} combines CLIP and MAE features to detect and localize edits produced by diverse generative models. Despite these advances, passive methods rely on population-level forensic patterns or generic realness priors inferred from the query image. Without an image-specific authenticated reference, they cannot directly determine whether a region remains consistent with the protected generation state.

\begin{figure*}[t]
    \centering
    \includegraphics[width=0.92\textwidth]{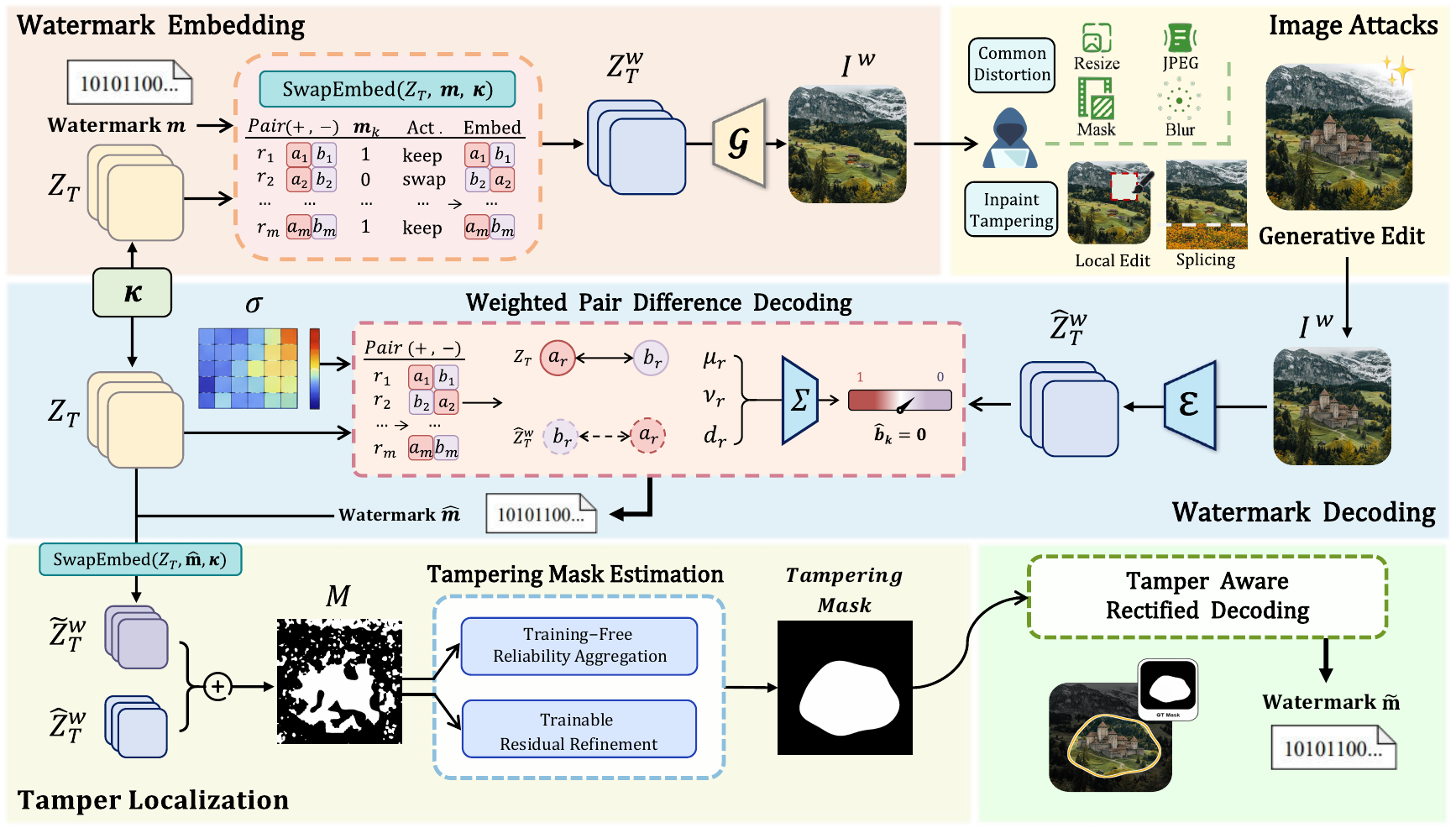}
    \caption{
    Watermarking pipeline. Latent values are rearranged into a watermarked latent and passed through the generator to form a watermarked image. Then, inverting a suspect image yields a latent, from which weighted pair difference decoding extracts a provisional watermark. For tamper localization, the watermark and key reconstruct a latent reference; comparison with the inverted latent yields a tampering mask. Finally, the tampering mask guides rectified decoding.
    }
    \label{fig:overview}
\end{figure*}

\subsection{Provenance Verification and Tamper Localization}
\looseness=-1
Proactive image forensics embeds authentication cues before distribution, allowing provenance and local integrity to be assessed from a common protected signal. EditGuard~\cite{zhang2024editguard} establishes this formulation for copyright protection and tamper-agnostic localization in AIGC editing. More recent diffusion-native approaches integrate both tasks with the generative latent. StableGuard~\cite{yang2025stableguard} develops a unified copyright-protection and localization framework for latent diffusion models. TAG-WM~\cite{chen2025tagwm} uses separate copyright and localization watermarks and feeds the predicted tamper region back into decoding. GenPTW~\cite{gan2026genptw} combines complementary latent embedding mechanisms with a tamper aware extractor. A related line emphasizes adversarial robustness rather than joint signal design. PAI~\cite{liu2026pai} employs diffusion-based semantic deflection so that aggressive watermark removal causes observable semantic deviation.
Complementary to these approaches, we couple provenance and localization through a key-reconstructable latent reference derived from the recovered watermark payload. 

\microtypesetup{activate=false}
\section{Method}
\label{sec:method}
\subsection{Overview}
\label{sec:overview}

Our method is developed in four successive parts, with the workflow
summarized in Figure~\ref{fig:overview}. \emph{Value Preserving Watermark
Embedding} first encodes the payload by ordering latent pairs while retaining
the sampled latent values. \emph{Weighted Pair Difference Decoding} then recovers a provisional watermark from the inverted suspect image by combining pairwise differences according to signal margins. Using this payload,
\emph{Authenticated Reference Tamper Localization} reconstructs the expected
authenticated latent reference and converts its disagreement with the inverted latent variable into a tampering map, either directly or with an optional learned refinement module to obtain tampering mask. Finally, \emph{Tamper Aware Rectified Decoding} uses the tampering map to reduce the contribution of suspicious carrier pairs and obtain the final payload estimate. These four parts connect embedding, initial decoding, localization, and final decoding through the shared latent pair structure, as illustrated in Figure~\ref{fig:overview}.
\subsection{Value Preserving Watermark Embedding}
\label{sec:embedding}

To establish a decodable correspondence between the initial latent variable \(Z_T\) and its watermarked counterpart while preserving the sampled latent values, we use disjoint latent pairs as watermark carriers. The two possible orderings of each pair represent a binary state through their relative orientation, enabling watermark embedding solely by exchanging existing latent elements.
Let \(\mathbf m=(m_1,\ldots,m_K)\in\{0,1\}^K\) denote a \(K\)-bit watermark. Let \(\kappa\) denote the image-specific secret key. A deterministic pseudorandom number generator seeded by \(\kappa\)
generates the initial latent variable $Z_T \in \mathbb{R}^{C \times H \times W}$ from $\mathcal{N}(\mathbf{0}, \mathbf{I})$.
Authorized verifiers obtain \(\kappa\) through a trusted channel.
The Supplementary Material (SM) specifies its derivation and provisioning.

Let \(\mathcal I^+=\{f:Z_{T,f}>0\}\) and
\(\mathcal I^-=\{f:Z_{T,f}<0\}\) denote the indices of positive and negative
coefficients, respectively. We sort each set by \(|Z_{T,f}|\) and match
indices of equal rank. The first
\(P=\min(|\mathcal I^+|,|\mathcal I^-|)\) ranks yield \(P\) disjoint,
opposite-sign pairs with similar magnitudes.
The \(\kappa\)-keyed Pseudo-Random Number Generator (PRNG) permutes these pairs. We retain the first \(K\lfloor P/K\rfloor\) pairs and divide them equally into
\(\{\mathcal P_1,\ldots,\mathcal P_K\}\), leaving the remainder unused. All
pairs in \(\mathcal P_k\) carry bit \(m_k\), so every bit has the same number
of carriers. For SD2.1, this gives approximately 31 pairs per bit;
the SM gives the exact allocation. For
\(r\in\mathcal P_k\), let \(a_r\in\mathcal I^+\) and
\(b_r\in\mathcal I^-\), such that \(Z_{T,a_r}>0\) and \(Z_{T,b_r}<0\). Thus, the original ordering \((a_r, b_r)\) has a positive pair difference. To randomize the correspondence between message bits and pair orientations, the \(\kappa\)-keyed PRNG generates a binary orientation mask \(\mathbf q\), with one entry \(q_r\in\{0,1\}\) assigned to each selected pair \(r\). We retain the original ordering when \(m_k \oplus q_r=1\) and swap it otherwise:
\begin{equation}
\left(
Z^{w}_{T,a_r},
Z^{w}_{T,b_r}
\right)
=
\begin{cases}
\left(Z_{T,a_r}, Z_{T,b_r}\right), & m_k\oplus q_r=1,\\
\left(Z_{T,b_r}, Z_{T,a_r}\right), & m_k\oplus q_r=0.
\end{cases}
\end{equation}
Consequently, the watermarked pair difference is positive when \(m_k \oplus q_r=1\) and negative otherwise.

Applying these operations to all selected pairs yields \(Z_T^w=\operatorname{SwapEmbed}(Z_T,\mathbf m;\kappa)\).
$\operatorname{SwapEmbed}$ only permutes existing latent values and introduces no additive perturbation. It therefore preserves the latent value multiset and empirical marginal distribution, while modifying only their positional arrangement.
Finally, the frozen generator \(\mathcal{G}\), consisting of the denoising model and VAE decoder, maps \(Z_T^w\) and the text prompt \(p\) to the watermarked image \(I^w\).

\subsection{Weighted Pair Difference Decoding}
\label{sec:differential-decoding}
VAE encoding and diffusion inversion cannot exactly recover the original watermarked latent variable, and the resulting errors vary across spatial locations. 
We decode watermark bit by weighting pairwise observations according to their clean signal margins and the inversion uncertainty at each coordinate, estimated
from held-out clean watermarked images. 

Given a suspect image \(I^w\) and a claimed record handle, the verifier retrieves the authenticated record and uses \(\kappa\) to regenerate the initial latent variable \(Z_T\) and carrier randomness. The image is encoded by $\mathcal{E}$ using the VAE encoder and inverted under an empty text condition to obtain the inverted latent variable \(\widehat Z_T^w\). This protocol performs record-conditioned verification rather than blind search over an owner's generation records. The verifier reconstructs the coordinate pairs \(r = (a_r,b_r)\) by applying the same pairing rule to \(Z_T\), and regenerates their assignments to \(\mathcal P_k\) and the orientation mask \(\mathbf q\) from \(\kappa\).
Each coordinate pair \(r=(a_r,b_r)\) specifies two fixed latent coordinates, which are used to access the corresponding elements in both \(Z_T\) and \(\widehat Z_T^w\). For each reconstructed coordinate pair, we define its observed pair difference, clean pair difference, and pair difference error variance estimate as
\begin{equation}
\left\{
\begin{aligned}
d_r
&=
\widehat Z^w_{T,a_r}
-
\widehat Z^w_{T,b_r},\\
\mu_r
&=
Z_{T,a_r}-Z_{T,b_r}
=
|Z_{T,a_r}|+|Z_{T,b_r}|,\\
\nu_r
&=
\sigma_{a_r}^2+\sigma_{b_r}^2.
\end{aligned}
\right.
\label{eq:pair-statistics}
\end{equation}
Here, \(d_r\) is the observed pair difference in the inverted latent variable,
\(\mu_r\) denotes the clean pair difference between the corresponding values in \(Z_T\), and \(\nu_r\) is a diagonal calibration estimate for the pair difference error variance. The values \(\sigma_{a_r}\) and \(\sigma_{b_r}\) are obtained from a fixed inversion uncertainty map \(\boldsymbol{\sigma}\in\mathbb R_{+}^{C\times H\times W}\), whose entries represent the coordinatewise standard deviations of inversion errors estimated on a separate calibration set. Details of its construction and underlying assumptions are provided in the SM.

For all pairs assigned to message bit \(m_k\), we use \(q_r\) to correct the sign of each observed pair difference and then compute a weighted sum:
\begin{equation}
\widehat h_k
=
\sum_{r\in\mathcal P_k}
(1-2q_r)
\underbrace{\frac{\mu_r}{\nu_r}}_{w_r}
d_r.
\label{eq:differential-score}
\end{equation}
The weight \(w_r\) favors pairs with large clean margins and small calibrated
diagonal variance. It is motivated by the approximation above,
whose conditional LLR derivation is provided in the SM; we do not claim that it is generally optimal
for correlated or distribution-shifted inversion errors.
The provisional watermark is decoded
bitwise as \(\widehat m_k=\mathbf 1[\widehat h_k\geq0]\).

\subsection{Authenticated Reference Tamper Localization}
\label{sec:tamper-localization}

We localize tampering by comparing the inverted latent variable \(\widehat Z_T^w\) with an authenticated latent reference \(\widetilde Z_T^w\), reconstructed using the image-specific key \(\kappa\) and {the provisionally decoded payload \(\widehat{\mathbf m}^{(0)}\).}



\subsubsection{Authenticated Reference Reconstruction}
\label{sec:reference-reconstruction}
Given \(Z_T\), \(\widehat{\mathbf m}^{(0)}\), and the \(\kappa\)-derived carrier randomness, the verifier reconstructs the authenticated latent reference:
\begin{equation}
\widetilde Z_T^w
=
\operatorname{SwapEmbed}
\!\left(
Z_T,\widehat{\mathbf m}^{(0)},\kappa
\right).
\label{eq:reference-reconstruction}
\end{equation}
When the provisional watermark is correct, \(\widetilde Z_T^w\) reproduces the
pair orientations of the original watermarked latent. Incorrect bits reverse
the corresponding pair groups. Because each bit is represented by spatially
dispersed pairs, a few decoding errors produce isolated mismatches rather than
a coherent tampered region and can be suppressed by spatial aggregation or
learned refinement.

\subsubsection{Sign Mismatch Evidence}
\label{sec:sign-mismatch}
Local image manipulation breaks the correspondence between the inverted latent variable \(\widehat Z_T^{w}\) and the authenticated latent reference \(\widetilde Z_T^{w}\) within the affected region. 
In unmodified regions, their signs remain largely consistent despite VAE reconstruction and inversion errors. We define an element-wise binary mismatch tensor \(M\in\{0,1\}^{C\times H\times W}\), where \(M_{cij}=1\) if \(\widehat Z^w_{T,cij}\) and \(\widetilde Z^w_{T,cij}\) have different signs, and \(M_{cij}=0\) otherwise.

Manipulated regions therefore exhibit a higher local mismatch density,
providing evidence for tamper localization.

\subsubsection{Training-Free Reliability Aggregation}
\label{sec:training-free-localization}
For the training-free (TF) branch, not all sign observations are equally reliable. Since zero is the decision boundary of the sign function, a reference value close to zero may change sign under a small inversion error, whereas a large-magnitude value is more stable. 
We therefore use the magnitude of the authenticated latent reference as the sign reliability. Let \(\widetilde Z^w_{T,c}\) denote the \(c\)-th channel of \(\widetilde Z_T^w\). We aggregate the channel-wise evidence as
\begin{equation}
S
=
\frac{
\sum_{c=1}^{C}
\left|\widetilde Z^w_{T,c}\right|
\odot M
}{
\sum_{c=1}^{C}
\left|\widetilde Z^w_{T,c}\right|
+\epsilon
}.
\label{eq:training-free-score}
\end{equation}
Here, \(\odot\) denotes element-wise multiplication and \(\epsilon>0\) ensures
numerical stability. Channel-wise normalization yields a weighted map \(S\in\mathbb R^{H\times W}\), downweighting unstable near-zero elements
without a learned confidence estimator or separate localization payload.
Gaussian smoothing suppresses isolated inversion errors and produces the
continuous score \(\overline S\). A validation-selected threshold then gives
the latent-space mask \(\widehat G\). Further details are provided in
the SM.


\subsubsection{Trainable Residual Refinement}
\label{sec:trainable-localization}
To better capture complex tampering patterns and boundaries beyond fixed spatial aggregation, we provide an optional trainable (TA) branch based on Dense Variation Region Detector (DVRD)~\cite{chen2025tagwm}. 
To complement the binary sign cue, we construct a mismatch-gated continuous
residual:
\begin{equation}
R
=
M
\odot
\min\!\left(
\frac{
\left|
\widehat Z^w_T-\widetilde Z^w_T
\right|
}{\rho},
1
\right),
\label{eq:trainable-residual}
\end{equation}
where \(\rho=4\) is a clipping threshold used to suppress extreme residuals.
We concatenate the two cues along the channel dimension to obtain \([M;R]\in\mathbb R^{2C\times H\times W}\). The trained DVRD maps the concatenated cues \([M;R]\) to a \(C\times H\times W\) continuous latent tampering mask, which is decoded by the VAE decoder to obtain the image-space mask. Detailed network settings are provided in the SM.

\subsection{Tamper Aware Rectified Decoding}
\label{sec:tamper-aware-redecoding}
Local manipulation corrupts only a subset of latent carriers. We therefore use the predicted tampering map to suppress contaminated evidence in a second decoding pass.

Let \(P^{\mathrm{tam}}\in[0,1]^{H\times W}\) be the tampering map at the
latent resolution, with larger values indicating stronger manipulation
evidence. We set \(P^{\mathrm{tam}}=\overline S\) for the TF branch.
For the TA branch, we apply a sigmoid to the image-space logits and
downsample the resulting probability map. Let \(\pi(c,i,j)=(i,j)\) map a latent
element to its spatial location. For pair \(r=(a_r,b_r)\), we define its
reliability as the mean predicted cleanliness of its endpoints:
\begin{equation}
u_r
=
1-
\frac{
P^{\mathrm{tam}}_{\pi(a_r)}
+
P^{\mathrm{tam}}_{\pi(b_r)}
}{2},
\qquad
u_r\in[0,1].
\label{eq:pair-clean-weight}
\end{equation}
A pair receives a large weight when both endpoints lie in regions predicted to be intact, while its contribution is reduced when either endpoint overlaps a suspicious region. We then incorporate \(u_r\) into the differential decoding score:
\begin{equation}
\widetilde h_k
=
\sum_{r\in\mathcal P_k}
u_r w_r(1-2q_r)d_r.
\label{eq:tamper-aware-score}
\end{equation}
The final watermark is decoded as
\(\widetilde m_k=\mathbf 1[\widetilde h_k\geq0]\). This second pass retains
evidence from intact regions while limiting the influence of predicted tampering.


\section{Experiments}
\label{sec_Exp}
\subsection{Experimental Setup}
\label{sec_Exp_Setup}

\paragraph{Models and protocol.}

We conduct the main experiments on Stable Diffusion~2.1
(SD2.1)~\cite{rombach2022latent} at $512\times512$ resolution and evaluate the
TA branch on FLUX.1-schnell~\cite{flux2024} to assess
cross-architecture transfer. Unless stated otherwise, we embed a $K=256$-bit
payload. Stage-specific generation, inversion, training, calibration, and
hardware details are provided in the SM.

\paragraph{Evaluation protocol.}
{Watermark detection is evaluated under eight conventional distortions and SD-based regeneration, while}
the main localization benchmark covers SD-Inpaint~\cite{rombach2022latent}, BrushNet~\cite{ju2024brushnet}, LaMA~\cite{lama_2022_wacv}, and
external-content splicing under clean and composite degraded conditions. Pixel-level
localization is evaluated only for spatially aligned edits; transformations
that destroy pixel correspondence are evaluated only for watermark robustness.
The complete manipulation taxonomy, severity settings, and split protocol are given in the SM. All experiments assume that the correct authenticated record handle is provided to the verifier; registry lookup is outside the reported runtime.

\paragraph{Baselines.}
For image quality and watermark detection, we compare with TreeRing~\cite{wen2023treerings}, Gaussian Shading (GS)~\cite{yang2024gaussianshading},
TAG-WM~\cite{chen2025tagwm}, EditGuard~\cite{zhang2024editguard},
GenPTW~\cite{gan2026genptw}, and PAI~\cite{liu2026pai}. The joint provenance
and localization comparison includes TAG-WM, EditGuard, GenPTW, and PAI, with
TruFor~\cite{guillaro2023trufor} as a passive forensic baseline. We use official
checkpoints and recommended inference settings when available.
{Quantitative comparisons use each baseline's native pipeline; TAG-WM readout on proposed latents is used only for the visualizations.}
\begin{table}[t]
    \centering
    
    \small
    \setlength{\tabcolsep}{0pt}
    \begin{tabular*}{\columnwidth}{
        @{\extracolsep{\fill}}
        l
        c@{\hspace{1.5pt}}
        c@{\hspace{1.5pt}}
        ccc@{}
    }
        \toprule
        Method & Clean$\uparrow$ & Attack Avg.$\uparrow$ & FID$\downarrow$ & CLIPScore$\uparrow$ & LPIPS$\downarrow$ \\
        \midrule
        None      & -- / -- & -- / -- & 71.84 & 0.3543 & -- \\
        GS & {1.00/100.00} & {0.9906/89.60} & {\underline{71.54}} & {0.3543} & 0.7524 \\
        {TreeRing} & {1.00/100.00} & {0.9168/45.09} & 72.17 & 0.3523 & 0.5033 \\
        TAG-WM & {1.00/100.00} & {0.9894/90.33} & 71.92 & {\textbf{0.3553}} & 0.7535 \\
        EditGuard & {1.00/100.00} & {0.7297/32.69} & 71.97 & 0.3529 & {\textbf{0.0106}} \\
        GenPTW & {1.00/100.00} & {0.9494/87.40} & 71.86 & 0.3544 & {\underline{0.0107}} \\
        PAI & {1.00/100.00} & {\underline{0.9976/95.04}} & 71.97 & 0.3536 & 0.7527 \\
        Proposed & {1.00/100.00} & {\textbf{0.9984/95.71}} & {\textbf{71.23}} & {\underline{0.3547}} & 0.7523 \\
        \bottomrule
    \end{tabular*}
    \caption{Watermark detection and image quality on SD2.1. Clean and
Attack Avg. report ROC-AUC/TPR at $0.1\%$ FPR; Attack Avg. averages {nine} distortions. Best and second-best attacked results are bold and underlined.}
    \label{tab:image_quality}
\end{table}

\begin{table*}[t]
\centering
\footnotesize
\setlength{\tabcolsep}{3pt}
\renewcommand{\arraystretch}{0.90}
\begin{tabular*}{\textwidth}{@{\extracolsep{\fill}}l*{8}{c}@{\hspace{2em}}*{8}{c}@{}}
\toprule
\textbf{Method}
& \multicolumn{4}{c}{\textbf{Clean}}
& \multicolumn{4}{c}{\textbf{Degraded}}
& \multicolumn{4}{c}{\textbf{Clean}}
& \multicolumn{4}{c}{\textbf{Degraded}} \\
\cmidrule(lr){2-5}\cmidrule(lr){6-9}
\cmidrule(lr){10-13}\cmidrule(l){14-17}

& \textbf{AUC} & \textbf{IoU} & \textbf{F1} & \textbf{BitAcc}
& \textbf{AUC} & \textbf{IoU} & \textbf{F1} & \textbf{BitAcc}
& \textbf{AUC} & \textbf{IoU} & \textbf{F1} & \textbf{BitAcc}
& \textbf{AUC} & \textbf{IoU} & \textbf{F1} & \textbf{BitAcc} \\
\midrule
& \multicolumn{8}{c}{\textbf{SD-Inpaint}}
& \multicolumn{8}{c}{\textbf{BrushNet}} \\
\cmidrule(lr){2-9}\cmidrule(l){10-17}
TAG-WM & \underline{0.962} & \underline{0.842} & \underline{0.913} & 0.966 & 0.754 & 0.543 & 0.670 & 0.866
& 0.973 & 0.867 & 0.928 & 0.988 & \underline{0.882} & 0.718 & 0.826 & 0.896 \\
GenPTW & 0.691 & 0.501 & 0.643 & 0.857 & 0.764 & 0.674 & 0.789 & 0.830
& 0.993 & 0.904 & 0.944 & 0.948 & 0.815 & 0.656 & 0.768 & 0.883 \\
EditGuard & 0.500 & 0.500 & 0.643 & 0.500 & 0.524 & 0.500 & 0.643 & 0.501
& \underline{0.998} & \underline{0.960} & \underline{0.979} & 0.949 & 0.666 & 0.500 & 0.643 & 0.686 \\
PAI & 0.906 & 0.834 & 0.909 & \textbf{1.000} & \underline{0.780} & \underline{0.693} & \underline{0.811} & \textbf{0.997}
& 0.956 & 0.891 & 0.942 & \textbf{1.000} & 0.831 & \underline{0.750} & \underline{0.851} & \textbf{0.997} \\
TruFor & 0.587 & 0.069 & 0.113 & -- & 0.575 & 0.080 & 0.128 & --
& 0.743 & 0.132 & 0.194 & -- & 0.643 & 0.092 & 0.143 & -- \\
Proposed & \textbf{0.997} & \textbf{0.944} & \textbf{0.971} & \underline{0.995} & \textbf{0.971} & \textbf{0.849} & \textbf{0.912} & \underline{0.957}
& \textbf{0.999} & \textbf{0.961} & \textbf{0.980} & \underline{0.995} & \textbf{0.981} & \textbf{0.878} & \textbf{0.930} & \underline{0.959} \\
\midrule
\textbf{Method}
& \multicolumn{8}{c}{\textbf{LaMA}}
& \multicolumn{8}{c}{\textbf{Splicing}} \\
\cmidrule(lr){2-9}\cmidrule(l){10-17}
TAG-WM & 0.967 & 0.843 & 0.914 & 0.989 & 0.770 & 0.549 & 0.674 & 0.899
& 0.976 & 0.882 & 0.937 & 0.986 & 0.769 & 0.553 & 0.677 & 0.891 \\
GenPTW & \underline{0.996} & 0.807 & 0.879 & 0.947 & \underline{0.843} & 0.579 & 0.691 & 0.892
& 0.993 & 0.896 & 0.938 & 0.944 & 0.823 & 0.662 & 0.770 & 0.881 \\
EditGuard & \textbf{0.999} & \underline{0.930} & \underline{0.961} & 0.949 & 0.619 & 0.500 & 0.643 & 0.679
& \underline{0.996} & \underline{0.960} & \underline{0.979} & 0.947 & 0.632 & 0.500 & 0.643 & 0.685 \\
PAI & 0.964 & 0.907 & 0.951 & \textbf{1.000} & 0.820 & \underline{0.738} & \underline{0.839} & \textbf{0.998}
& 0.946 & 0.873 & 0.932 & \textbf{1.000} & 0.823 & 0.737 & \underline{0.843} & \textbf{0.996} \\
TruFor & 0.744 & 0.125 & 0.180 & -- & 0.532 & 0.045 & 0.070 & --
& 0.994 & \textbf{0.965} & \textbf{0.980} & -- & \underline{0.930} & \underline{0.756} & 0.802 & -- \\
Proposed & \textbf{0.999} & \textbf{0.950} & \textbf{0.974} & \underline{0.997} & \textbf{0.973} & \textbf{0.857} & \textbf{0.916} & \underline{0.964}
& \textbf{0.999} & 0.948 & 0.973 & \underline{0.993} & \textbf{0.981} & \textbf{0.872} & \textbf{0.927} & \underline{0.954} \\
\bottomrule
\end{tabular*}
\caption{Localization and watermark verification.
Best and second-best localization results are bold and underlined. {The proposed method uses the TA branch
in this table and throughout the following evaluations,
unless otherwise stated. PAI reports image-level detection accuracy in the BitAcc columns.}}
\label{tab:task4_clean_degraded_onecolumn}
\end{table*}

\begin{figure*}[t]
    \centering
    \includegraphics[width=0.9\textwidth]{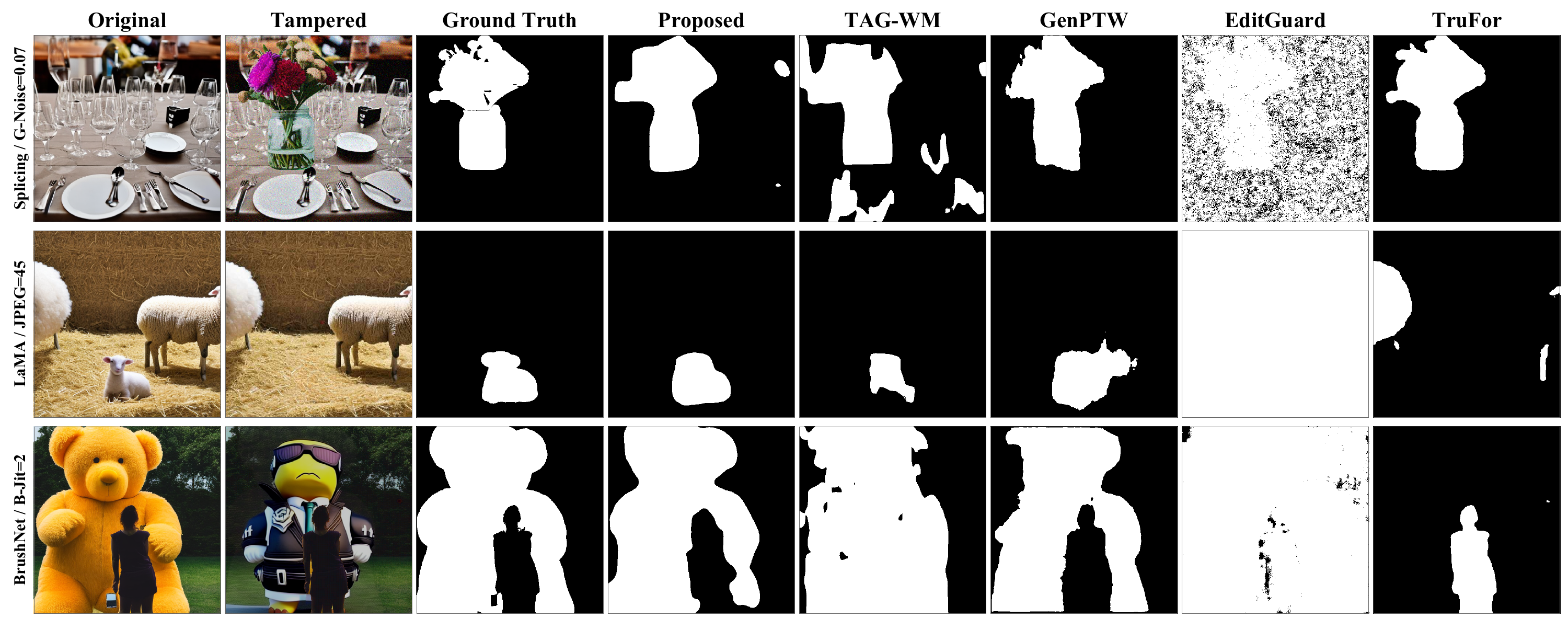}
    
    \caption{
        Qualitative tampering localization results under compound
        degradation. 
        Each row presents the original image, degraded tampered image, ground-truth mask, and localization results of the compared methods.
    }
    \label{fig:qualitative_compound_degradation}
\end{figure*}

\paragraph{Metrics.}
Population-level generation quality is assessed using FID~\cite{heusel2017gans} and CLIPScore~\cite{radford2021learning}. {Paired LPIPS measures the perceptual difference between each watermarked image and its corresponding unwatermarked image.} Watermark is evaluated using ROC-AUC, bit accuracy (BitAcc), and TPR at $0.1\%$ FPR. Tamper localization is measured by pixel-level AUC, IoU, and F1. 
Negatives include unwatermarked, wrong-key, wrong-message, and other-user samples. The protocol is detailed in the SM.

\subsection{Image Quality and Watermark Detection}
\label{sec:exp_watermark}
We examine whether watermarking affects generation quality and whether watermark detection remains robust under common distortions. Table~\ref{tab:image_quality} reports clean watermark-detection performance and its average under nine distortions.
The attacks are benign image distortions rather than tampering. For the unwatermarked baseline, ROC-AUC and TPR are not applicable because no watermark is embedded. Our method achieves the lowest FID of 71.23 while maintaining a CLIPScore of 0.3547, indicating no degradation in generation quality. It also achieves the strongest robustness, with {0.9984 ROC-AUC and 95.71\% TPR}. EditGuard and GenPTW achieve lower LPIPS because they embed a post-hoc perturbation into a generated host image. In contrast, latent-native methods may alter the denoising trajectory, so paired LPIPS reflects descriptive changes rather than a strictly comparable cross-paradigm ranking.

\subsection{Tamper Localization}
\label{sec:exp_localization}
Table~\ref{tab:task4_clean_degraded_onecolumn} presents quantitative
comparison. BitAcc uses rectified decoding when available and native decoding otherwise; PAI instead reports two-fold image-level detection accuracy.
It shows that competing methods often perform well only under specific cases. 
TruFor is strong on clean splicing, where compositing boundaries provide clear forensic cues. 
Our method remains competitive in all clean settings and leads all localization metrics across editing types after global degradation. 
Gains in AUC and overlap metrics indicate reliable pixel ranking and accurate binary localization under compound distortions.
After degradation, some baselines retain reasonable AUC despite larger IoU and F1 drops, indicating poor threshold transfer.
EditGuard shows nearly unchanged overlap scores in several degraded
settings, suggesting saturated or weakly discriminative masks. TruFor depends
more on editor-specific forensic traces, while PAI provides stronger
image-level verification than spatial localization. By comparing each query
with an image-specific authenticated reference, our method is less dependent
on particular editors or degradation artifacts. Decoding from predicted intact regions preserves high payload accuracy, enabling unified localization and watermark verification.
Figure~\ref{fig:qualitative_compound_degradation} shows that our masks track edited regions across three compound attacks and suppress responses in authentic areas, while baselines exhibit over-segmentation or missed regions. Additional comparisons are provided in the SM.

\paragraph{Cross-architecture localization on FLUX.1-schnell.}
Table~\ref{tab:flux_clean_degraded_onecolumn} further summarizes the same clean/degraded protocol on FLUX using the trainable branches of TAG-WM and the proposed method. Values are macro-averaged over the localization attacks; the degraded setting averages the four benign distortions used in Table~\ref{tab:task4_clean_degraded_onecolumn}. The proposed method remains higher across all metrics, improving clean AUC/IoU/F1 from 0.957/0.841/0.908 to 0.990/0.929/0.960. Under composite degradation, the corresponding gains are smaller but stable, with IoU and F1 increasing from 0.778 and 0.870 to 0.838 and 0.905. This indicates that the self-authentication mechanism transfers beyond the SD2.1 backbone, although the narrower degraded margin suggests that inversion and calibration quality remain more challenging on FLUX. 

\begin{table}[t]
\centering
\footnotesize
\setlength{\tabcolsep}{1.6pt}
\renewcommand{\arraystretch}{0.90}
\begin{tabular}{@{}l*{4}{c}*{4}{c}@{}}
\toprule
\textbf{Method}
& \multicolumn{4}{c}{\textbf{Clean}}
& \multicolumn{4}{c}{\textbf{Degraded}} \\
\cmidrule{2-5}\cmidrule{6-9}
& \textbf{AUC} & \textbf{IoU} & \textbf{F1} & \textbf{BitAcc}
& \textbf{AUC} & \textbf{IoU} & \textbf{F1} & \textbf{BitAcc} \\
\midrule
TAG-WM & \underline{0.957} & \underline{0.841} & \underline{0.908} & \underline{0.910}
& \underline{0.883} & \underline{0.778} & \underline{0.870} & \underline{0.768} \\
Proposed & \textbf{0.990} & \textbf{0.929} & \textbf{0.960} & \textbf{0.951}
& \textbf{0.946} & \textbf{0.838} & \textbf{0.905} & \textbf{0.837} \\
\bottomrule
\end{tabular}
\caption{Macro-averaged localization and watermark verification on
FLUX.1-schnell. 
}
\label{tab:flux_clean_degraded_onecolumn}
\end{table}

\begin{figure}[t]
    \centering
    \includegraphics[width=0.85\columnwidth]{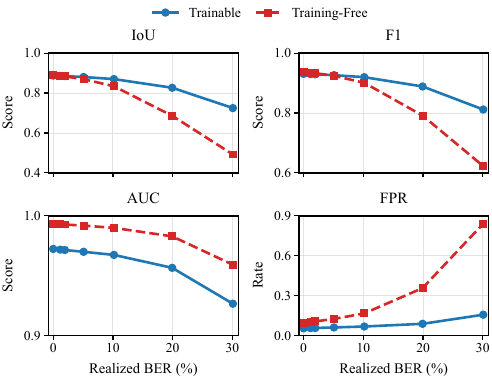}
    \caption{Effect of provisional watermark errors on
    reference tamper localization. 
    }
    \label{fig:bit_error_localization}
\end{figure}

\paragraph{Clean authentication.}
We calibrate method-specific detection thresholds on a disjoint validation set at a target FPR of $0.1\%$ and keep them fixed during testing. Our method achieves a $100\%$ TPR with a $0.1\%$ FAR and perfect BitAcc, while TAG-WM obtains a $100\%$ TPR, a $0\%$ FAR, and a $99.988\%$ BitAcc. Both methods produce negligible false tamper regions on clean watermarked images, with FPAs of $0.267\%$ and $0.234\%$, respectively. These results demonstrate that our method preserves essentially lossless payload recovery and reliable authentication while maintaining clean localization false alarms comparable to TAG-WM.

\microtypesetup{activate=true}
\paragraph{Tamper Localization under Watermark Decoding Errors.}
\label{sec:exp_rectified_decoding}
This experiment compares the TA and TF branches.
We vary the bit error rate (BER) in the provisional 256-bit watermark payload and report FPR for pixel-level tamper localization.
Since the provisional watermark is used to reconstruct the authenticated latent reference, decoding errors may propagate to localization and the subsequent mask-guided decoding pass. 
Figure~\ref{fig:bit_error_localization} shows that both branches tolerate small payload errors. 
At a realized BER of 5.08\%, the TA and TF branches lose only 0.7 and 2.0 IoU points, respectively.
Beyond 10\%, the TA branch is substantially more stable; at 30.08\% error, it retains an IoU of 0.725, outperforming the TF branch by 23.3 points. Although the AUC of the TF branch remains high (0.959), its FPR increases to 0.840, suggesting preserved score ranking but degraded threshold calibration. These results support that reliable provisional watermark decoding is sufficient for reference reconstruction under moderate errors, while learned refinement limits error propagation in more adverse cases.

\begin{table}[!t]
    \centering
    \footnotesize
    \setlength{\tabcolsep}{3pt}
    \renewcommand{\arraystretch}{0.9}
    \begin{tabular}{@{}lcccc@{}}
        \toprule
        \textbf{Setting}
        & \textbf{AUC} & \textbf{IoU}
        & \textbf{F1} & \textbf{BitAcc} \\
        \midrule
        
        Uniform decoding weights
        & \underline{0.973} & \underline{0.859}
        & \underline{0.918} & 0.941 \\
        Without rectified decoding
        & \textbf{0.976} & \textbf{0.864}
        & \textbf{0.921} & 0.939 \\
        TF localization
        & 0.939 & 0.718 & 0.822 & \underline{0.946} \\
        
        Full method
        & \textbf{0.976} & \textbf{0.864}
        & \textbf{0.921} & \textbf{0.958} \\
        
        \bottomrule
    \end{tabular}
    \caption{Ablations under editing followed
    by degradation.}
    \label{tab:core_ablation}
\end{table}

\begin{table}[t]
    \centering

    \footnotesize
    \setlength{\tabcolsep}{1.8pt}
    \renewcommand{\arraystretch}{0.90}
    \begin{tabular}{lccccc}
        \toprule
        Method & Gen.\&Emb. & Inv. & Dec./Loc. & Verify & E2E \\
        \midrule
        TAG-WM    & $1.287$ & $0.947$ & $0.001/0.035$ & $0.983$ & $2.269$ \\
        GenPTW    & $1.436$ & -- & $0.039/0.004$ & $0.044$ & $1.480$ \\
        EditGuard & $1.292$ & -- & {$0.052$} & {$0.052$} & $1.344$ \\
        PAI       & $4.137$ & $2.040$ & $0.001/0.130$ & $2.171$ & $6.308$ \\
        Proposed  & $1.284$ & $0.912$ & $0.003/0.002$ & $0.917$ & $2.200$ \\
        \bottomrule
    \end{tabular}
    \caption{Runtime per image (s). Gen.\&Emb., Inv., and Dec./Loc. denote
generation\&embedding, inversion, and decoding/localization time; ``--'' means not required. {Proposed includes TA localization, using the same branch as Table~\ref{tab:task4_clean_degraded_onecolumn}.}}
    \label{tab:efficiency}
\end{table}

\subsection{{Ablation of Decoding and Localization}}

Table~\ref{tab:core_ablation} ablates each component across the 32 degraded conditions in Table~\ref{tab:task4_clean_degraded_onecolumn}.
Decoding weights prioritize reliable pairwise observations, lifting BitAcc by 0.017 over uniform weights.
Rectified decoding yields the largest BitAcc gain by downweighting carrier pairs overlapping predicted tampered regions while preserving localization.
Finally, trainable refinement drives localization accuracy, improving IoU by 0.146 and F1 by 0.099 over TF localization.

\subsection{Computational Efficiency}
\label{sec:exp_efficiency}
Table~\ref{tab:efficiency} reports the per-image runtime on SD2.1. Our method requires 0.917~s for verification and 2.200~s end to end (E2E), making it 6.7\% and 3.0\% faster than TAG-WM, respectively. Notably, tampering localization adds only 1.6~ms of overhead, demonstrating that localization is obtained at negligible additional computational cost.

\section{Conclusion}
We introduced a diffusion watermarking framework for joint provenance verification and tamper localization.
By permuting latent pairs with opposite signs, the method encodes a watermark while preserving the sampled latent multiset. At verification, the verifier decodes the watermark from the value difference within each recovered latent pair. Each difference is weighted using the pair's signal margin and calibrated inversion uncertainty. The decoded watermark then reconstructs an authenticated latent reference.
Differences from this reference reveal manipulated regions and suppress
corrupted evidence during a second decoding pass. 
Experiments on diffusion and flow matching models demonstrate robust watermark detection and accurate tamper localization with minimal impact on image quality.



\microtypesetup{activate=false}
\section*{Acknowledgments}
{
This work was supported in part by the National Natural Science Foundation of China under Grants U22B2047, U23B2022, and 62302135, in part by the Shenzhen Science and Technology Program under Grants JCYJ20250604181211016 and SYSPG20241211174032004, and in part by the Open Research Fund of the State Key Laboratory of Blockchain and Data Security, Zhejiang University, under Grant A2657.}

\renewcommand{\bibfont}{\small}
\bibliography{aaai2027}

\clearpage

\appendix

\setcounter{figure}{0}
\setcounter{table}{0}
\setcounter{equation}{0}

\renewcommand{\thefigure}{S\arabic{figure}}
\renewcommand{\thetable}{S\arabic{table}}
\renewcommand{\theequation}{S\arabic{equation}}

\section*{Supplementary Material}

\section*{Overview}
The SM provides the details and analyses omitted from the main paper.
We first describe key provisioning, establish the carrier pair allocation
guarantee, and give the calibration, likelihood derivation, localization, and
training details needed for reproducibility. We then report additional
watermark detection and localization results, including rectified decoding,
sensitivity to tampered area, false alarms on clean images, and sensitivity to
the sampling scheduler and classifier free guidance (CFG) scale. Finally, we state the evaluated threat
model, limitations, and broader impact.
\section{Reproducibility and Implementation Details}
\label{app:implementation}
\subsection{Key Provisioning and Derivation for Each Image}
\label{app:key-management}
The image-specific secret key denoted by \(\kappa\) in the main paper corresponds to \(\kappa_i\) below, whose derivation from the owner master key and the authenticated per-image record is made explicit here.
Each owner is assigned a 256-bit master key \(K_u\), which is kept secret and
is never embedded in the image or included in its provenance record. An
authorized verifier either obtains \(K_u\) through an authenticated and
confidential channel or requests a trusted key management service to perform
the required derivation. The concrete key management and key-exchange
mechanisms are deployment specific and outside the scope of this work.

For each image \(i\), the owner samples a fresh 128-bit nonce \(n_i\) and
represents the generation configuration using a compact identifier \(c_i\).
The corresponding provenance record is defined as \(R_i=(n_i,c_i)\).
It is stored in a confidential, integrity-protected registry and is accessible
only to authorized verifiers through the record handle associated with the
verification request. The image-specific key is derived as
\begin{equation}
\kappa_i=\operatorname{PRF}_{K_u}(\mathtt{image}\|n_i\|c_i).
\end{equation}
We further apply domain separation to derive independent pseudorandom streams
for latent variable sampling (LVS), pair permutation (PP), and orientation masking (OM) as
\begin{equation}
s_i^{d}=\operatorname{PRF}_{\kappa_i}(d),\qquad
d\in\{\mathtt{LVS},\mathtt{PP},\mathtt{OM}\}.
\end{equation}

The \(\mathtt{latent}\) stream deterministically samples
\(Z_T^{(i)}\sim\mathcal N(0,\mathbf I)\), while the
\(\mathtt{pair}\) and \(\mathtt{mask}\) streams reproduce the pair permutation
and orientation masks, respectively. Thus, an authorized verifier can
reconstruct all image-specific embedding randomness from \((K_u,R_i)\)
without storing the initial latent. Neither \(R_i\) nor any secret key
material is embedded in the released image. The record \(R_i\) remains
confidential and integrity is protected, while \(K_u\), \(\kappa_i\), and the
derived streams remain secret.

\section{Pair Allocation Guarantee}
\label{sec:appendix_pair_allocation}

\paragraph{Motivation.}
Our watermark represents each payload bit using multiple pairs of latent
coefficients with opposite signs. Although the number of available pairs
varies slightly across latent realizations, our allocation rule does not assign
pairs independently to individual bits. Instead, it gives every payload bit
the same number of pairs for each realized latent variable. We characterize
this common count theoretically and verify the result using the latent sampler
employed by our implementation.

\paragraph{Allocation rule.}
For SD2.1, the initial latent contains
\(N=4\times64\times64=16{,}384\) scalar coefficients, and the payload contains
\(K=256\) bits. Let \(X\) denote the number of positive coefficients in an
i.i.d.\ standard Gaussian latent variable. Ignoring the zero-probability event
of sampling an exact zero, \(X\sim\operatorname{Binomial}(N,1/2)\). Since each pair contains one positive and one negative coefficient, the number of available opposite-sign pairs is \(P=\min(X,N-X)=N/2-|X-N/2|\). We denote the common number of pairs assigned to each message bit by \(J=\lfloor P/K\rfloor\), so that \(|\mathcal P_k|=J\) for every \(k\), with at most \(K-1\) pairs left unused.

The implementation constructs the \(P\) pairs, applies a keyed permutation,
and assigns the first \(KJ\) permuted pairs to the \(K\) message bits in
equal-sized contiguous blocks. The remaining \(P-KJ\) pairs are unused. The
permutation changes which pairs carry each bit but not how many are assigned.
Consequently, the minimum and maximum pair counts across bits are both \(J\);
the allocation is not a balls-into-bins process.

\paragraph{Exact distribution for SD2.1.}
The probability mass function of the common pair count is
\begin{equation}
    \Pr(J=j)
    =
    2^{-N}
    \sum_{\substack{x=0,\ldots,N:\\
    \left\lfloor \min(x,N-x)/K \right\rfloor=j}}
    \binom{N}{x}.
    \label{eq:pair_count_pmf}
\end{equation}
For \(N=16{,}384\) and \(K=256\), the exact expectations are
\(\mathbb{E}[P]=8{,}140.9362\),
\(\mathbb{E}[P/K]=31.8005\), and
\(\mathbb{E}[J]=31.0062\). The difference between the last two values is due
to discarding the remainder \(P-KJ\). The lower-tail probabilities are
\(\Pr(J<31)=6.1204\times10^{-5}\) and
\(\Pr(J<30)=1.1435\times10^{-15}\).

\paragraph{Empirical verification.}
We additionally evaluate 10,000 consecutive latent-stream PRNG seeds, from
\(5\) to \(10{,}004\). For each seed, we initialize a CPU
\texttt{torch.Generator}, sample a \(4\times64\times64\) FP32 tensor with
\texttt{torch.randn}, count its positive and negative coefficients, and compute the resulting per-bit allocation as \(|\mathcal P_k|=\lfloor\min(X,N-X)/K\rfloor\). This experiment directly verifies the latent sampler and pair count calculation used by the swap based implementation. It does not instantiate or evaluate the platform level master key provisioning and PRF derivation described in the preceding subsection.

\begin{table}[t]
    \centering
    \caption{Exact and empirical distributions of the number of pairs assigned
    to each SD2.1 payload bit. Empirical results use 10,000 latent-stream PRNG
    seeds.}
    \label{tab:pair_allocation}
    \small
    \setlength{\tabcolsep}{3pt}
    \begin{tabular}{@{}ccrr@{}}
        \toprule
        Pairs & Scalar positions & Empirical & Exact \\
        \midrule
        32 & 64 & \(66/10{,}000\)      & \(6.2334\times10^{-3}\) \\
        31 & 62 & \(9{,}932/10{,}000\) & \(9.9371\times10^{-1}\) \\
        30 & 60 & \(2/10{,}000\)       & \(6.1204\times10^{-5}\) \\
        \(\leq 29\) & \(\leq 58\) & \(0/10{,}000\) &
        \(1.1435\times10^{-15}\) \\
        \bottomrule
    \end{tabular}
\end{table}

The empirical mean number of available pairs is \(8{,}141.4738\), compared
with the exact expectation of \(8{,}140.9362\). Before flooring, the empirical
and theoretical means are \(31.8026\) and \(31.8005\) pairs per bit; after
flooring, they are \(31.0064\) and \(31.0062\), respectively. Two of the
10,000 seeds yield \(J=30\). Under Eq.~\eqref{eq:pair_count_pmf}, the
probability of observing at least two such seeds is approximately \(12.6\%\),
which is consistent with ordinary finite-sample variation.

\begin{figure}[t]
    \centering
    \includegraphics[width=\linewidth]{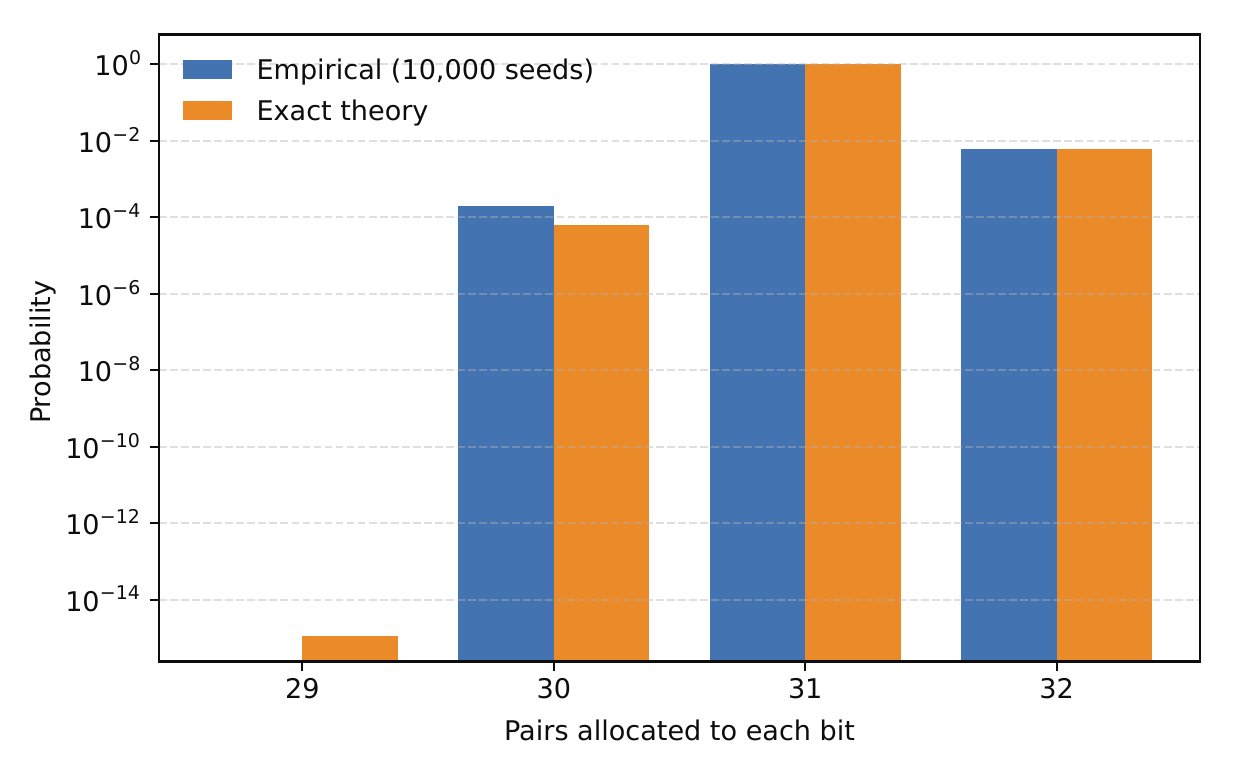}
    \caption{Empirical and exact distributions of the common number of
    opposite-sign pairs assigned to each SD2.1 payload bit. The vertical axis
    is logarithmic.}
    \label{fig:pair_count_distribution}
\end{figure}

\paragraph{Interpretation.}
The ratio \(16{,}384/256=64\) counts scalar positions rather than coefficient
pairs. Because each pair contains two scalar positions, the relevant reference
is \(32\) pairs per bit. For SD2.1, the allocation provides
\(31\)--\(32\) pairs, or \(62\)--\(64\) scalar positions, per bit with
probability \(99.99388\%\).

\paragraph{Extension to FLUX.1-schnell.}
At \(512\times512\) resolution, our FLUX.1-schnell implementation uses an
initial latent of shape \(16\times64\times64\), giving \(N=65{,}536\) scalar
coefficients for the same \(K=256\)-bit payload. Applying the same exact
calculation gives \(\mathbb{E}[P]=32{,}665.8712\),
\(\mathbb{E}[P/K]=127.6011\), and \(\mathbb{E}[J]=126.9580\). The exact
probabilities of \(J=128\), \(127\), and \(126\) are \(0.31167\%\),
\(95.18040\%\), and \(4.50170\%\), respectively, while
\(\Pr(J<126)=6.2285\times10^{-5}\). Thus, every FLUX payload bit receives
\(126\)--\(128\) pairs, or \(252\)--\(256\) scalar positions, with probability
\(99.99377\%\).

\subsection{Inversion Uncertainty Calibration}
\label{app:uncertainty-calibration}

The uncertainty map \(\boldsymbol{\sigma}\) is estimated once offline for
each diffusion architecture. We generate approximately \(10{,}000\)
unattacked images under the same generation and inversion configuration
used in evaluation. The calibration images are generated independently
of the evaluation images, although they may be conditioned on prompts
from the same corpus.

For calibration image \(i\), let \(Z_T^{(i)}\) denote its source latent
variable and let \(\widehat Z_T^{(i)}\) be the latent variable recovered
by inversion. We compute the coordinatewise inversion error
\(E^{(i)}=\widehat Z_T^{(i)}-Z_T^{(i)}\). For each latent coordinate
\(j=(c,h,w)\), its uncertainty is estimated by the empirical standard
deviation
\begin{equation}
\sigma_j =
\sqrt{
\frac{1}{N_{\mathrm{cal}}-1}
\sum_{i=1}^{N_{\mathrm{cal}}}
\left(E_j^{(i)}-\bar{E}_j\right)^2
}.
\label{eq:uncertainty_calibration}
\end{equation}
where \(N_{\mathrm{cal}}\) is the number of calibration images,
and \(\bar{E}_j\) denotes the sample mean of the inversion
errors at coordinate \(j\) over the calibration set.

This produces an architecture-specific uncertainty map
\(\boldsymbol{\sigma}\in\mathbb R_{+}^{C\times H\times W}\), where larger
values indicate coordinates with less stable inversion behavior. The
map is computed separately for SD2 and FLUX, yielding shapes
\(4\times64\times64\) and \(16\times64\times64\), respectively. The same
offline calibration protocol is used for both architectures.

During decoding, the stored map is converted into the pair difference
error variance estimate
\begin{equation}
\nu_r =
\bar{\sigma}_{a_r}^{\,2}
+
\bar{\sigma}_{b_r}^{\,2},
\qquad
\bar{\sigma}_j=\max(\sigma_j,10^{-3}),
\end{equation}
where \(a_r\) and \(b_r\) are the two coordinates of pair \(r\). This
expression follows from the diagonal approximation that inversion
errors at the two coordinates are independent. In our implementation,
the uncertainty map remains fixed for all subsequent evaluations:
neither per-image rescaling nor test-time updating is applied.

\subsection{Conditional LLR Derivation under a Diagonal Gaussian Approximation}
\label{app:llr-derivation}

For pair \(r\in\mathcal P_k\), define the orientation-corrected
observation as \(s_r=(1-2q_r)d_r\). For this derivation only, we assume
that the pair observations are conditionally independent and follow
\(s_r\mid m_k=b\sim
\mathcal N((2b-1)\mu_r,\nu_r)\), where \(b\in\{0,1\}\).

Under equal bit priors, conditional independence allows the
log-likelihood ratio to be written as a sum over the carrier pairs:

\begin{equation}
\begin{aligned}
\Lambda_k
&=
\sum_{r\in\mathcal P_k}
\log
\frac{p(s_r\mid m_k=1)}
     {p(s_r\mid m_k=0)}
\\
&=
\sum_{r\in\mathcal P_k}
\frac{(s_r+\mu_r)^2-(s_r-\mu_r)^2}
     {2\nu_r}
\\
&=
2\sum_{r\in\mathcal P_k}
\frac{\mu_r}{\nu_r}s_r
=
2h_k^{(0)}.
\end{aligned}
\end{equation}

Therefore, with equal bit priors, the maximum-likelihood decision is
\(\widehat m_k^{(0)}=\mathbf 1[\widehat h_k^{(0)}\geq0]\), and the conditional
model motivates \(w_r=\mu_r/\nu_r\) as the pair reliability weight. Under the stated diagonal Gaussian approximation and equal bit
priors, the resulting likelihood-ratio rule is optimal within the
assumed model. In practical diffusion inversion, this model provides
a tractable approximation for deriving the pair reliability weight,
rather than a claim of universal optimality.

\subsection{Training-Free Localization Details}
\label{app:training-free-localization}

Training Free Reliability Aggregation produces the continuous
latent-space score \(S\in[0,1]^{H\times W}\) defined in
Eq. (5). The weighted aggregation in that
equation already reduces the channel dimension; therefore, no
additional channel averaging or VAE decoding is applied in this
branch.

We first smooth \(S\) on the latent grid using a Gaussian kernel,
\begin{equation}
\overline S=\mathcal G_{\sigma_s}(S),
\end{equation}
where \(\sigma_s=2.0\) is measured in latent pixels. Gaussian filtering
uses replicated boundary values. For image-space localization, we bilinearly resize \(\overline S\) to the image resolution without
corner alignment, obtaining \(S^{\mathrm{img}}\), and produce the
binary image-space tampering mask as
\(G^{\mathrm{img}}=\mathbf 1[S^{\mathrm{img}}\geq\tau]\).
The resulting mask is used for localization visualization and
overlap-based evaluation.

We select the threshold on an auxiliary validation split containing
50 independently generated source images from the COCO prompt corpus,
indexed from 1000 to 1049. Each source image is evaluated under 15
lightweight synthetic tampering configurations, comprising five
configurations from each of three transformation families:
crop-based replacement, rectangular region removal, and logo
insertion. These transformations are used only for threshold
selection and are not included in the reported localization
benchmark.

We evaluate the shared threshold candidates
\(\tau\in\{0,0.01,\ldots,1.00\}\) by pooling the pixel predictions
across all validation images and tampering configurations. The single
global threshold maximizing pooled pixel micro F1 is selected. Since
pooled micro F1 is a monotonic function of pooled micro IoU, the same
candidate also maximizes pooled micro IoU. This procedure gives
\(\tau=0.29\).

The selected threshold is subsequently fixed for all reported
TF evaluations. In particular, none of the editor-based
manipulations in the reported localization benchmark is used for
threshold selection, and neither manipulation-specific threshold
tuning nor threshold adaptation during testing is performed. As a
stability check, 2,000 image-level bootstrap resamples of the
validation split yield a median selected threshold of \(0.29\), with
the central 95\% of selected values lying in
\([0.29,0.30]\). This narrow range indicates that the selected
operating point lies on a stable performance plateau.

Thresholding is required only to obtain the binary image-space mask
used for visualization and overlap-based evaluation. Tamper Aware
Rectified Decoding instead operates directly on the continuous
latent-space score by setting \(P^{\mathrm{tam}}=\overline S.\)
Consequently, the pair cleanliness score \(u_r\) preserves the continuous
tampering confidence and is unaffected by image-space resizing or
binary thresholding.

\subsection{DVRD Architecture and Training}
\label{app_DVRD:implementation}
We initialize the TA branch from the released TAG-WM DVRD, whose
U-Net accepts a four-channel input and predicts a four-channel continuous
mask latent. We expand its first convolution for the eight-channel input
$[M;R]$ by retaining the released weights for the mismatch channels and
zero-initializing those for the residual channels; the remaining weights
are transferred directly and all layers are subsequently fine-tuned. To construct the
supervision target, each binary tampering mask is mapped to $[-1,1]$,
replicated across three channels, and encoded using the mode of the frozen
VAE encoder. Training jointly minimizes latent MSE and image-space
binary-cross-entropy and soft Dice losses after VAE decoding, with equal
weights. The VAE remains frozen while gradients from the image-space losses
are propagated to DVRD. Training and validation sets are partitioned by base prompt, ensuring that manipulated variants of the same generated image do not cross
splits. The test prompts and images are disjoint from both training and validation data.

\paragraph{SD2.1 training.}
Training consists of two stages. The first stage uses $5{,}000$ watermarked
base images generated equally with DDIM~\cite{song2021ddim},
UniPC~\cite{zhao2023unipc}, PNDM~\cite{liu2022pseudo},
DEIS~\cite{zhang2023deis}, and DPM-Solver~\cite{lu2022dpm}. Five crop
strengths, five pixel-drop strengths, and five logo configurations are
applied to every image, producing $75{,}000$ samples. A prompt-level
$0.95:0.05$ split gives $71{,}250$ training and $3{,}750$ validation
samples without sharing manipulated variants of the same image across the
splits. This stage uses the original watermarked latent variable as the
reference and is trained for $100$ epochs with Adam, a learning rate of
$10^{-3}$, and a batch size of $256$. The checkpoint with the highest
validation image-space IoU initializes the second stage.

The second stage adapts the model to reference reconstruction errors.
Each sample provides both an oracle-reference input, constructed from the
original watermarked latent variable, and a replay-reference input,
constructed from the provisionally decoded watermark payload; their losses
are averaged. We use $150$ additional base images. Five manipulated-area ratios from
$0.3$ to $0.7$ yield $750$ training samples. We train for $20$ epochs with Adam, a learning
rate of $10^{-4}$, and a batch size of $8$. Checkpoint selection uses
image-space IoU on replay-reference validation inputs only. All reported
evaluations use the native zero-logit decision boundary, with no threshold
selection on test data.

\paragraph{FLUX adaptation.}
For FLUX.1-schnell, we expand the same U-Net to accept $32$ channels and
predict a $16$-channel continuous mask latent, initialize it from the
fine-tuned SD2.1 model by channel-wise weight replication, and fine-tune all
layers using the FLUX VAE and the same objectives. We perform two-fold
prompt-level cross-fitting over $400$ base images. Each image contributes
one clean and $28$ manipulated samples covering crop, pixel drop and logo, for $11{,}600$ samples in total. In each
fold, $180$ prompts ($5{,}220$ samples) are used for training, $20$ prompts
($580$ samples) for model selection, and the opposite $200$ prompts
($5{,}800$ samples) for testing. Thus, every reported prediction is
generated out of fold. Each model is trained for $15$ epochs using Adam
with a learning rate of $10^{-4}$ and a batch size of $16$, and is selected
by held-out IoU at the fixed zero-logit decision boundary.

\begin{table*}[t]
    \centering
    \caption{ROC-AUC / TPR under clean and attacked conditions using
    the pooled negatives of Table~\ref{tab:image_quality}.
    TPR is reported as a percentage at $\mathrm{FPR}\leq 0.1\%$.}
    \label{tab:auc_tpr}
    \scriptsize
    \setlength{\tabcolsep}{2.0pt}
    
    \begin{tabular}{lcccccccccc}
        \toprule
        Method & Clean & Brightness & C-Trans & G-Blur & G-Noise
               & JPEG & P-Drop & RRC & Resize & SD \\
        \midrule
        TreeRing
        & \textbf{1.00} / \textbf{100.00}
        & 0.9296 / 51.60
        & 0.9253 / 19.00
        & \underline{0.9876} / \underline{73.20}
        & 0.9172 / 29.20
        & 0.9418 / 23.60
        & 0.9353 / 28.40
        & 0.6204 / 0.00
        & \underline{0.9939} / \underline{81.20}
        & \underline{0.9998} / 99.60 \\
        GS
        & \textbf{1.00} / \textbf{100.00}
        & \underline{1.00} / \underline{99.60}
        & \textbf{1.00} / \textbf{100.00}
        & \textbf{1.00} / \textbf{100.00}
        & \underline{1.00} / \underline{99.80}
        & \textbf{1.00} / \textbf{100.00}
        & \underline{0.9999} / 99.00
        & 0.9150 / 8.00
        & \textbf{1.00} / \textbf{100.00}
        & \textbf{1.00} / \textbf{100.00} \\
        TAG-WM
        & \textbf{1.00} / \textbf{100.00}
        & 0.9965 / 99.20
        & \textbf{1.00} / \textbf{100.00}
        & \textbf{1.00} / \textbf{100.00}
        & \textbf{1.00} / \textbf{100.00}
        & \textbf{1.00} / \textbf{100.00}
        & 0.9999 / \underline{99.40}
        & 0.9079 / 14.40
        & \textbf{1.00} / \textbf{100.00}
        & \textbf{1.00} / \textbf{100.00} \\
        EditGuard
        & \textbf{1.00} / \textbf{100.00}
        & 0.9950 / 94.20
        & 0.9959 / 84.20
        & 0.4720 / 0.00
        & 0.8667 / 2.00
        & 0.9023 / 14.40
        & 0.9999 / \underline{99.40}
        & 0.5070 / 0.00
        & 0.3950 / 0.00
        & 0.4337 / 0.00 \\
        GenPTW
        & \textbf{1.00} / \textbf{100.00}
        & 0.9992 / 97.60
        & \underline{1.00} / \underline{99.80}
        & \textbf{1.00} / \textbf{100.00}
        & 0.9988 / 96.00
        & 0.9999 / 99.00
        & 0.9985 / 94.40
        & 0.5486 / 0.00
        & \textbf{1.00} / \textbf{100.00}
        & 0.9994 / \underline{99.80} \\
        PAI
        & \textbf{1.00} / \textbf{100.00}
        & \textbf{1.00} / \textbf{100.00}
        & \textbf{1.00} / \textbf{100.00}
        & \textbf{1.00} / \textbf{100.00}
        & \textbf{1.00} / \textbf{100.00}
        & \textbf{1.00} / \textbf{100.00}
        & \textbf{1.00} / \textbf{100.00}
        & \underline{0.9787} / \underline{55.40}
        & \textbf{1.00} / \textbf{100.00}
        & \textbf{1.00} / \textbf{100.00} \\
        Proposed
        & \textbf{1.00} / \textbf{100.00}
        & 0.9997 / 98.00
        & \textbf{1.00} / \textbf{100.00}
        & \textbf{1.00} / \textbf{100.00}
        & 1.00 / \underline{99.80}
        & \underline{1.00} / \underline{99.60}
        & 0.9999 / 99.00
        & \textbf{0.9860} / \textbf{65.00}
        & \textbf{1.00} / \textbf{100.00}
        & \textbf{1.00} / \textbf{100.00} \\
        \bottomrule
    \end{tabular}
\end{table*}

\begin{figure*}[t]
    \centering
    \includegraphics[width=0.95\textwidth]{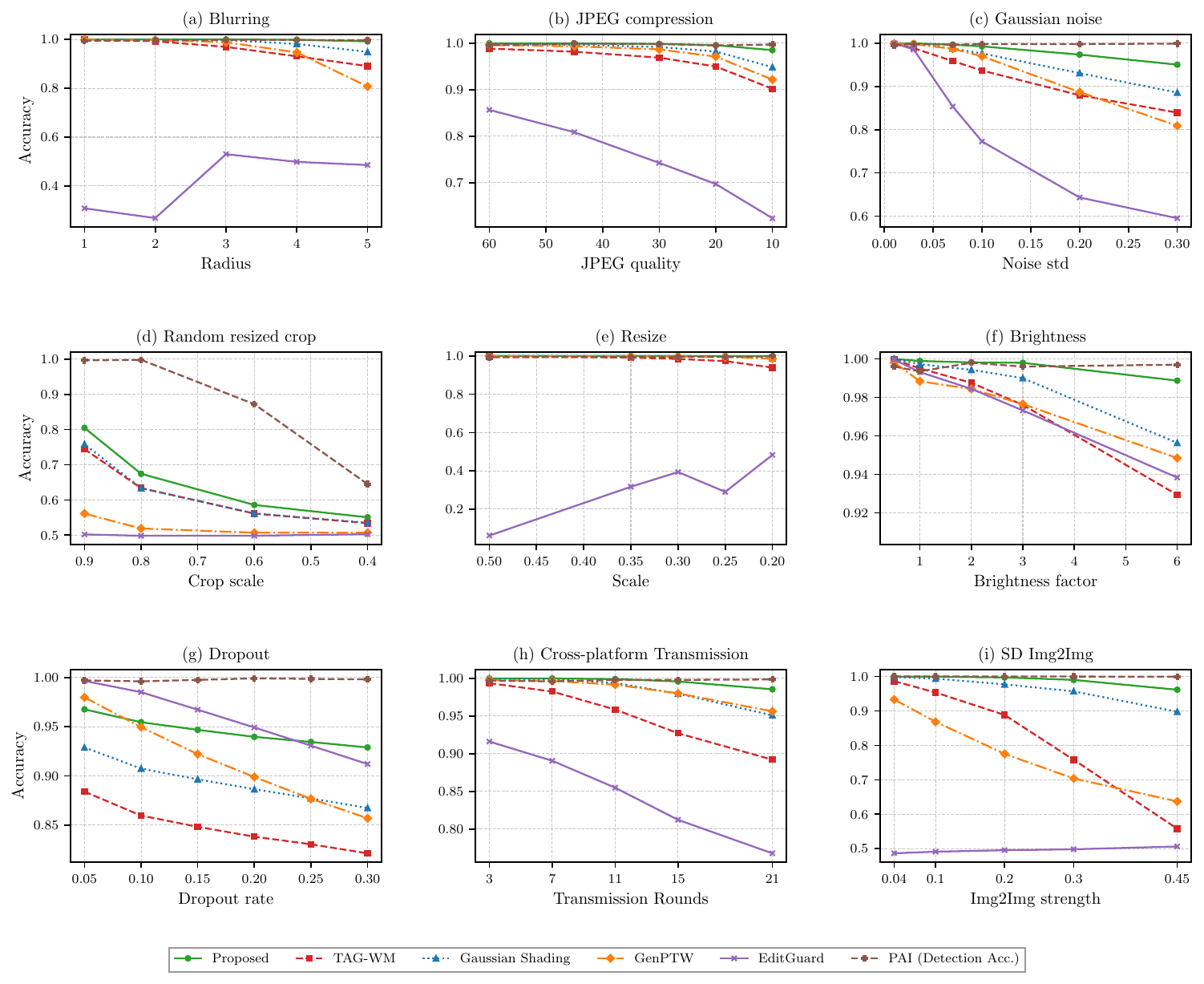}
    \caption{
Bit recovery under nine image degradation attacks. The proposed
method remains robust to appearance transformations, compression,
pixel corruption, repeated cross-platform transmission, and global
empty-prompt Img2Img regeneration. For JPEG, RRC, and resizing,
smaller horizontal-axis values indicate stronger attacks. In the
Img2Img panel, Proposed and TAG-WM are reported using their
localization-assisted re-decoding paths.
}
    
    \label{fig:bitacc_3x3}
\end{figure*}


\section{Additional Experimental Results}
\label{app:experiments}
\subsection{Evaluation Protocol and Computing Details}
\label{app:evaluation-protocol}
Experiments are implemented in PyTorch and run on an NVIDIA L40 GPU. {For Table~1 detection, all methods use images generated with DDIM. For Table~1 image quality and Table~2 localization, GenPTW and EditGuard use images generated with DPM-Solver Multistep, while the other methods use DDIM. Generation uses 50 steps and a CFG scale of 7.5.}

{In Table~2, TAG-WM, PAI, and our method use a DDIM inversion update with 50 configured steps, an empty prompt, and a CFG scale of 1. GenPTW, EditGuard, and TruFor operate directly on the edited images.} For FLUX.1-schnell, we follow its native inference protocol and use the FlowMatchEulerDiscreteScheduler with five sampling steps and a guidance scale of 3.5; this distilled model is designed to operate without explicit CFG.

{For each method and condition in Table~1 of the main paper, we evaluate 500 positive scores against 1,500 negative scores drawn equally from the applicable categories. Table~\ref{tab:negative_categories} lists the negative categories used for each method.}

{For the degraded results in Table~2 of the main paper, we apply four distortions separately after editing: brightness jitter (2), Gaussian blur (3), Gaussian noise (0.07), and JPEG compression (quality 30). The LaMA example in Figure~3 illustrates JPEG compression at quality 45.}

{For the ablation study in Table~4 of the main paper, we evaluate each variant on the same 400 images under each of the 32 degraded conditions from Table~2 and average the results equally across conditions.}

We evaluate post-generation operations in three groups.
\emph{Benign distortions} comprise brightness, cross-platform
transmission (C-Trans), Gaussian blur (G-Blur), Gaussian noise
(G-Noise), JPEG compression (JPEG), probabilistic dropout (P-Drop),
random resized crop (RRC), resizing (Resize), and regeneration with
SD2.1 (SD).
\emph{Local inpainting attacks} comprise SD-Inpaint, BrushNet, and
LaMA. SD-Inpaint regenerates a region conditioned on a binary mask, and we
directly use the pipeline output without post-hoc pixel-space
compositing. Consequently, the output is not constrained to reproduce
the original pixels exactly outside the mask, and changes may also
occur in those regions. BrushNet also regenerates the masked region, after which
we apply its official soft blending: generated pixels are retained
inside the binary mask, while a \(21\times21\) Gaussian-blurred mask
provides a feathered transition outside the boundary. LaMA uses its
official hard compositing rule, retaining the predicted content
inside the binary mask and the original image outside it.
\emph{Splicing attacks} hard-composite content from an external donor
image inside the binary mask while retaining the original pixels
outside it. For all four localization attacks, the original binary
mask is used as the ground truth. All operations use fixed,
predefined parameters and do not adapt to verifier outputs.
For a binary
reference mask $G\in\{0,1\}^{H\times W}$, we define the actual mask area
ratio as $|G|/(HW)$. Local generative edits and splicing use
$\{0.3,0.4,0.5,0.6,0.7\}$; these values describe realized mask coverage, not
an editing strength parameter. 
Pixelwise localization assumes spatial alignment. Consequently, geometric transformations that destroy pixel correspondence are included only when evaluating ownership robustness, rather
than pixelwise localization. 

\subsection{Ownership Detection under Common Distortions}
\label{app:payload_recovery}

Table~\ref{tab:auc_tpr} provides detailed ownership detection results
under clean conditions and nine fixed attack settings. Brightness uses
\texttt{ColorJitter} with a brightness argument of \(6\), corresponding
to a randomly sampled brightness factor in \([0,7]\). G-Blur applies a
Gaussian blur with radius \(4\), while G Noise adds zero mean Gaussian
noise with standard deviation \(0.3\) relative to the normalized image
range, followed by clipping to the valid pixel range. JPEG uses quality
\(q=10\), and P Drop independently sets each pixel to zero with
probability \(p=0.3\). RRC fixes both the crop area scale and aspect
ratio to \(0.6\) and resizes the crop back to the original resolution.
Resize first reduces both spatial dimensions to \(0.2\) of their
original sizes and then restores the original resolution using bilinear
interpolation. The SD setting performs one inversion generation pass
without averaging over multiple attack strengths.

C-Trans is our custom channel transcoding stress test. It successively
alternates between two platform inspired JPEG transcoding pipelines for
21 rounds. The first pipeline limits the maximum image edge to \(1280\)
pixels and targets a file size below \(500\) KB, starting from JPEG
quality \(80\). The second limits the maximum edge to \(1440\) pixels,
targets a file size below \(800\) KB, starts from quality \(85\), and
additionally applies mild sharpening. When a target size is exceeded,
the JPEG quality is reduced in steps of \(5\), with a minimum quality of
\(30\). These pipelines are intended to approximate repeated practical
channel processing rather than reproduce the exact behavior of any
particular platform.

Each cell in Table~\ref{tab:auc_tpr} reports ROC-AUC followed by TPR
at $\mathrm{FPR}\leq 0.1\%$. Averaging the nine attack columns gives
the Attack Avg.\ results in Table~\ref{tab:image_quality}.
Table~\ref{tab:negative_categories} reports a separate evaluation
by negative category. Proposed, TAG-WM, and Gaussian Shading use
256-bit payloads. EditGuard and GenPTW retain their native 64-bit
payloads, and TreeRing and PAI use their native verification
procedures. For a payload-matched comparison, the performance of our
method with a 64-bit payload is reported subsequently.

Our method maintains an AUC of at least \(0.9997\) and a TPR of at
least \(98.00\%\) under all evaluated conditions except RRC. Its
advantage is most pronounced under RRC, where it achieves \(0.9860\)
AUC and \(65.00\%\) TPR, compared with \(0.9787\) and \(55.40\%\)
for the strongest competing method, PAI. These results demonstrate
robust ownership detection at the image level and should not be
interpreted as exact recovery of the entire 256-bit payload.
Bold and underlined values denote the best and second-best results
for each metric before rounding, respectively.

\paragraph{Failure modes.}
EditGuard was fine-tuned using only a limited set of relatively mild
distortions and can fail outside this range. Under several stronger
attacks, its recovered bits become systematically anticorrelated with
the registered payload, causing BitAcc to fall below the chance level
of \(0.5\). As the decoded output becomes fully randomized under still
stronger corruption, BitAcc may return toward \(0.5\); such a rebound
does not indicate improved recovery.

TAG-WM exhibits a different failure mode under Img2Img regeneration.
Across the evaluated strength range, its initial decoding BitAcc
decreases from \(0.9869\) to \(0.8413\), indicating that a substantial
fraction of its payload remains recoverable before localization.
However, its localization assisted BitAcc decreases from \(0.9866\) to
\(0.5578\), while the mean area predicted as tampered increases from
\(2.3\%\) to \(97.0\%\). Global regeneration is therefore increasingly
interpreted as spatially extensive tampering, leaving too few usable
watermark replicas for reliable re-decoding.

\paragraph{Payload Recovery across Distortion Severities}

Figure~\ref{fig:bitacc_3x3} reports performance over the
complete severity range of each degradation. Bit accuracy is reported
for methods carrying payloads, whereas the PAI curve represents its
detection accuracy and is included only as a reference. For our method
and TAG-WM, the Img2Img panel reports results obtained using their
localization assisted re-decoding paths.

Our method demonstrates the strongest overall payload recovery
robustness. It achieves the highest BitAcc among methods carrying
payloads at the strongest evaluated setting of all nine attacks and
remains stable under blurring, JPEG compression, Gaussian noise,
resizing, brightness perturbation, pixel dropout, and C-Trans. RRC is
the most destructive conventional degradation: our BitAcc decreases
from \(0.8047\) to \(0.5506\) as the crop scale decreases from \(0.9\)
to \(0.4\). Nevertheless, our method remains the best performing
payload method throughout the evaluated RRC range.

The advantage also persists under cumulative channel processing and
global generative degradation. After 21 rounds of C-Trans, our method
retains a BitAcc of \(0.9855\). Under empty prompt Img2Img regeneration,
its re-decoded BitAcc decreases only from \(0.9999\) at strength
\(0.04\) to \(0.9616\) at strength \(0.45\), while the strongest
payload baseline at the latter setting reaches \(0.8977\).
\begin{table}
\centering
\small
\setlength{\tabcolsep}{1pt}
\renewcommand{\arraystretch}{1.08}
\begin{tabular}{lccccc}
\toprule
Method
& Clean$\uparrow$
& Attack Avg.$\uparrow$
& FID$\downarrow$
& CLIPScore$\uparrow$
& LPIPS$\downarrow$ \\
\midrule
EditGuard
& \textbf{1.00/100.00}
& 0.7293/32.08
& 71.97
& 0.3529
& \textbf{0.0106} \\

GenPTW
& \textbf{1.00/100.00}
& \underline{0.9467/87.30}
& \underline{71.86}
& \textbf{0.3544}
& \underline{0.0107} \\

Proposed-64
& \textbf{1.00/100.00}
& \textbf{0.9970/95.69}
& \textbf{70.87}
& \underline{0.3536}
& 0.7534 \\
\bottomrule
\end{tabular}%
\caption{Watermark detection and image quality results under the
64-bit setting, with attacked performance averaged over nine attacks. }
\label{tab:sd21_64bit_detection_quality}
\end{table}

\begin{table}
    \centering
    \small
    \setlength{\tabcolsep}{0.4pt}
    \renewcommand{\arraystretch}{1.08}

        \begin{tabular}{lcccccccc}
            \toprule
            & \multicolumn{4}{c}{\textbf{Clean}}
            & \multicolumn{4}{c}{\textbf{Degraded}} \\
            \cmidrule(lr){2-5}
            \cmidrule(lr){6-9}

            Method
            & AUC$\uparrow$
            & IoU$\uparrow$
            & F1$\uparrow$
            & BitAcc$\uparrow$
            & AUC$\uparrow$
            & IoU$\uparrow$
            & F1$\uparrow$
            & BitAcc$\uparrow$ \\
            \midrule

            GenPTW
            & \underline{0.918}
            & 0.777
            & 0.851
            & \underline{0.924}
            & \underline{0.811}
            & \underline{0.643}
            & \underline{0.755}
            & \underline{0.872} \\

            EditGuard
            & 0.873
            & \underline{0.838}
            & \underline{0.891}
            & 0.836
            & 0.610
            & 0.500
            & 0.643
            & 0.638 \\

            Proposed-64
            & \textbf{0.998}
            & \textbf{0.953}
            & \textbf{0.976}
            & \textbf{1.000}
            & \textbf{0.975}
            & \textbf{0.915}
            & \textbf{0.953}
            & \textbf{0.989} \\
            \bottomrule
        \end{tabular}%
    \caption{Localization and watermark verification results averaged over
    four tampering methods under the 64-bit setting.}
    \label{tab:localization_64bit_average}
\end{table}

\subsection{Payload Matched Evaluation}
\label{sec:payload_matched_evaluation}

To control for differences in payload length, we additionally compare
Proposed-64 with EditGuard and GenPTW in their native 64 bit settings.
As shown in Table~\ref{tab:sd21_64bit_detection_quality}, all three methods achieve
saturated clean detection. When averaged over the nine distortions,
Proposed-64 achieves \(0.9970\) AUC and \(95.69\%\) TPR, compared with
\(0.9467\) and \(87.30\%\) for the strongest baseline, GenPTW. It also
obtains the lowest FID while maintaining a comparable CLIPScore. The
paired LPIPS difference follows the cross paradigm behavior discussed
above.

Table~\ref{tab:localization_64bit_average} further shows that Proposed-64
achieves the best localization and payload recovery performance across
all reported metrics. Under additional degradation, it retains
\(0.975\) localization AUC, \(0.915\) IoU, \(0.953\) F1, and \(0.989\)
BitAcc. These payload matched results confirm that the advantages in
detection, localization, and recovery persist under an equal payload
length.

\begin{figure*}[!t]
    \centering
    \includegraphics[width=\textwidth]{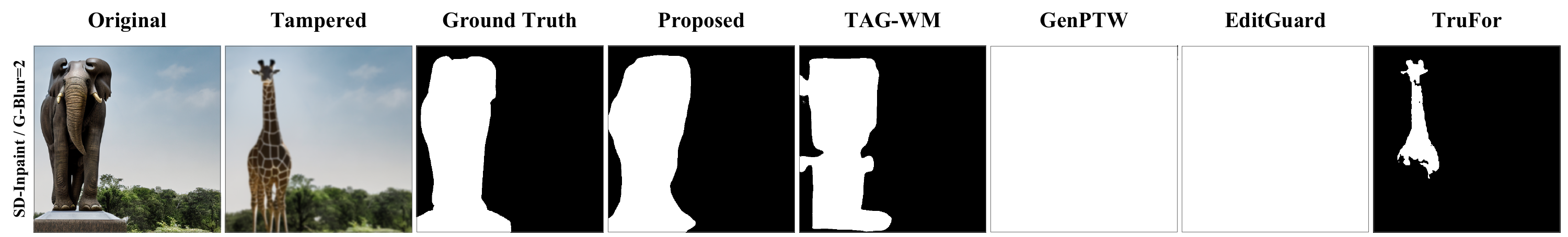}
    
    \caption{
    Qualitative tampering localization results under compound degradation. The row presents the original image, degraded tampered image, ground truth mask, and localization results of the compared methods. In this example, GenPTW and EditGuard predict nearly the entire image as tampered.
    }
    \label{fig:sd-tamper-inpaint}

    \vspace{0.5\baselineskip}
    
    \includegraphics[width=\textwidth]{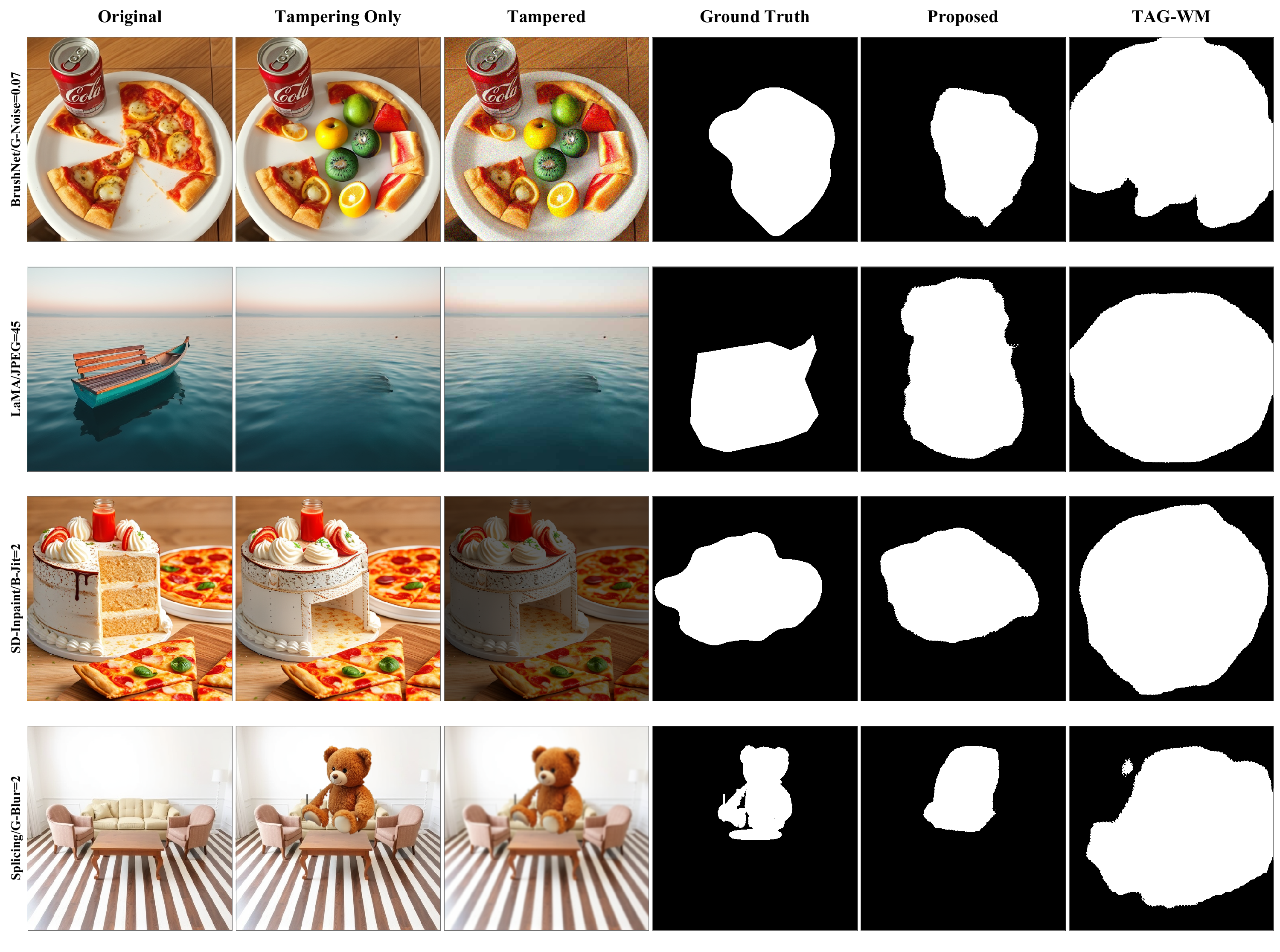}
    
    \caption{    
    Qualitative tampering localization results on FLUX generated images under compound degradation. Each row shows the original image, the intermediate result after tampering only, degraded tampered image, ground truth mask, and localization results of Proposed and TAG-WM.
    }
    
    \label{fig:flux-tamper}
\end{figure*}

\begin{figure*}[!t]
    \centering
    \includegraphics[width=\textwidth]{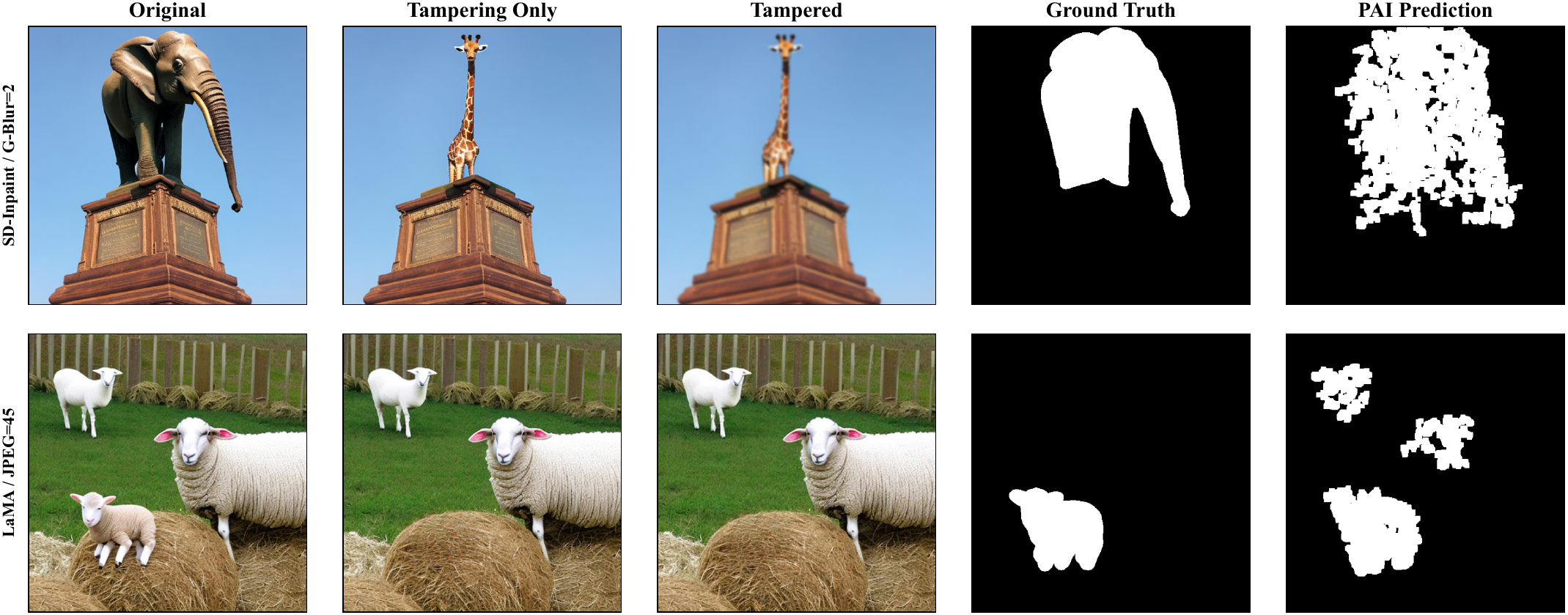}
    
    \caption{
    Qualitative tampering localization results of PAI under compound degradation. Each row shows the original image, the intermediate result after tampering only, degraded tampered image, ground truth mask, and the PAI predicted localization mask.
    }
    \label{fig:sd-tamper-PAI}
\end{figure*}

\begin{figure}[t]
    \centering
    \includegraphics[width=\linewidth]
    {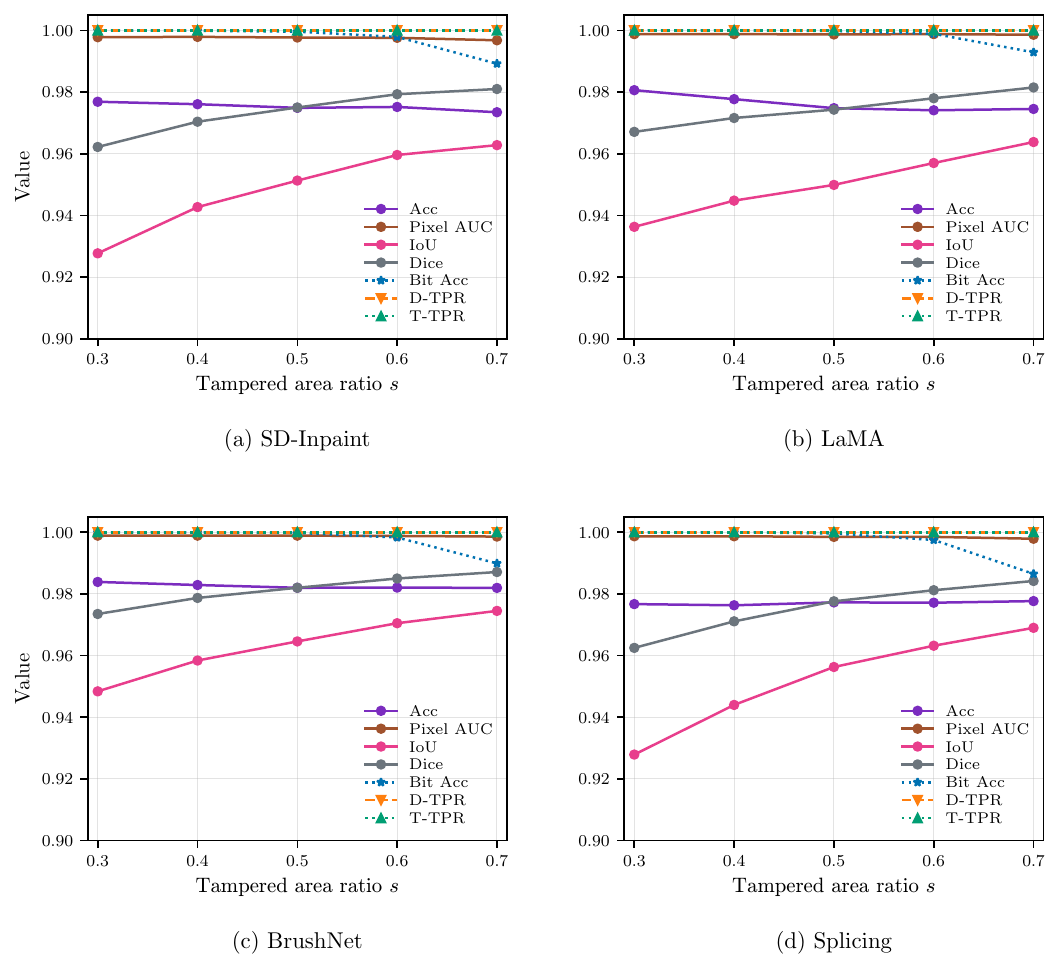}
    \caption{
Sensitivity of the proposed method to the tampered-area ratio $s$
under SD-Inpaint, LaMA, BrushNet, and image splicing. Larger tampered
regions improve localization overlap, while post-localization
watermark recovery, detection, and tampering localization remain reliable.
}
    \label{fig:local_2x2}
\end{figure}

\subsection{Effect of Tampered Area Ratio}
\label{sec:tampering_area_sensitivity}
Table~2 of the main paper reports localization performance averaged over
tampered-area ratios $s\in\{0.3,0.7\}$. To assess sensitivity to the tampered
area, we extend the evaluation to $s\in\{0.3,0.4,0.5,0.6,0.7\}$ for SD-Inpaint, LaMA, BrushNet, and image splicing. 
Each editor--ratio setting is evaluated on 1,000 images. As shown in
Figure~\ref{fig:local_2x2}, we report pixel accuracy,
pixel AUC, IoU, Dice, watermark bit accuracy after localization,
detection true-positive rate (D-TPR), and tracing true-positive rate
(T-TPR).

The localization performance consistently improves as the tampered
region becomes larger. Averaged over the four attacks, IoU increases
from $0.9351$ at $s=0.3$ to $0.9675$ at $s=0.7$, while Dice increases
from $0.9663$ to $0.9835$. The corresponding IoU improvements are
$0.0351$, $0.0275$, $0.0261$, and $0.0411$ for SD-Inpaint, LaMA,
BrushNet, and splicing, respectively. This trend is expected because
a larger manipulated region provides stronger spatial evidence, while
a fixed-width boundary error accounts for a smaller fraction of the
target region. Pixel AUC remains nearly saturated across all
settings, ranging from $0.9968$ to $0.9989$, indicating that the
predicted localization scores reliably separate tampered and authentic
pixels. Pixel accuracy also remains stable within
$[0.9735, 0.9839]$. Since the foreground-to-background ratio changes
with $s$, we regard IoU, Dice, and pixel AUC as more informative than
raw pixel accuracy for this analysis.

Importantly, increasing the tampered area has only a minor influence
on copyright recovery. The average post-localization BitAcc decreases
from $1.00$ at $s=0.3$ to $0.9896$ at $s=0.7$. Even under the
strongest setting, the BitAcc values remain $0.9892$, $0.9929$,
$0.9899$, and $0.9865$ for SD-Inpaint, LaMA, BrushNet, and splicing,
respectively. Moreover, D-TPR remains $1.0$ for every attack and
tampering strength. Under the fixed, validation-selected 256-bit
record-conditioned verification protocol, the detection threshold
corresponds to 166 matched bits. The worst individual sample retains
200 matched bits and therefore remains above this threshold. These
results show that increasing the tampered area has little effect on
payload recovery or verification of the supplied provenance claim.

\subsection{Qualitative Tamper Localization}
\label{app:qualitative_localization}

Figures~\ref{fig:sd-tamper-inpaint}--\ref{fig:sd-tamper-PAI}
provide representative localization results across watermarking
methods and diffusion frameworks.

For comparisons on SD2.1, we construct content aligned inputs while
accounting for differences among watermark embedding mechanisms.
For a controlled comparison with TAG-WM, we reinterpret the
watermarked latent variable produced by Proposed using the latent
partitioning and de-embedding rules of TAG-WM. This produces the
corresponding localization reference pattern \(W_{\mathrm{loc}}\)
and copyright reference pattern \(W_{\mathrm{cop}}\). TAG-WM applies
the same readout rules to the inverted suspect latent variable and
compares the extracted patterns with these references. This
construction evaluates the TAG-WM readout under a shared latent
reference rather than its native embedding procedure.

For GenPTW, we decode the aligned diffusion latent using its
watermark aware VAE. For EditGuard, we embed its watermark into the
aligned RGB host using the official image hiding procedure. We then
retain the same reviewed tamper content within the ground truth
region while preserving each method specific watermarked host
outside it. Consequently, the scene layout, tamper content, target
region, and degradation are aligned, although the resulting inputs
are not necessarily pixel identical.

PAI is evaluated separately because its watermark is coupled to
key dependent initial noise and the early denoising trajectory.
Reusing an arbitrary shared latent or applying PAI to an existing
host image would depart from its native embedding protocol.
We therefore construct semantically matched PAI examples using the
same source semantics, edit category, and degradation setting, rather
than claiming exact pixel correspondence.

The SD Inpaint examples use the raw inpainting output without
compositing the original pixels back outside the edit mask.
Accordingly, the operation may introduce low magnitude changes over
large portions of the image in addition to the intended semantic
replacement. The ground truth mask denotes the semantic edit region,
while these background changes are treated as nuisance variation.
Under this challenging setting, the GenPTW and EditGuard localizers
may produce near full image predictions. In contrast, our method
remains concentrated around the semantic replacement, indicating
better separation between widespread background drift and localized
tamper evidence.

The FLUX.1-schnell examples show less precise localization than their
SD2.1 counterparts. Under our FLUX configuration, lower inversion
fidelity produces stronger discrepancies in unmodified regions,
reducing the separation between benign inversion error and genuine
tamper residuals. The resulting masks can therefore contain broader
responses and less accurate boundaries. This observation highlights
that reference guided localization remains dependent on the fidelity
of the underlying diffusion inversion.

\begin{table}[t]
    \centering
    \caption{Clean-image authentication and localization false alarms.
    BitAcc is reported on a \([0,1]\) scale; all other values are percentages.}
    \label{tab:clean_authentication}
    \setlength{\tabcolsep}{2.4pt}
    \begin{tabular}{lcccc}
        \toprule
        Method & FAR$\downarrow$ & TPR$\uparrow$ &
        BitAcc$\uparrow$ & FPA$\downarrow$ \\
        \midrule
        TAG-WM
        & \textbf{0.000}
        & \textbf{100.000}
        & 0.9999
        & \textbf{0.234} \\
        Proposed
        & 0.100
        & \textbf{100.000}
        & \textbf{1.0000}
        & 0.267 \\
        \bottomrule
    \end{tabular}
\end{table}

\subsection{Authentication of Clean Images and False Alarms}
\label{app:clean_authentication}
Using payload agreement as the ownership score, we calibrate a
method-specific threshold on 2,000 disjoint validation samples at a
target FPR of \(0.1\%\) and keep it fixed during testing.
Unwatermarked images serve as negatives, and the validation and test
splits share neither prompts nor images. As shown in
Table~\ref{tab:clean_authentication}, both methods achieve a \(100\%\) TPR.
Our method attains a BitAcc of \(1.0000\) with a \(0.1\%\) FAR, whereas
TAG-WM obtains \(0.9999\) BitAcc and \(0\%\) FAR. At their fixed
localization thresholds, both methods also yield low FPA on clean
watermarked images (\(0.267\%\) vs.\ \(0.234\%\)). Overall, our method
provides essentially lossless payload recovery while maintaining
clean-image false alarms comparable to TAG-WM.

\subsection{Configuration Sensitivity}
\label{app:generalization}

\paragraph{Sampling Scheduler Sensitivity}
Table~\ref{tab:sampler_sensitivity} evaluates whether the watermark recovery and localization pipeline depends on the sampling scheduler.  
Each setting uses the proposed method with SD2.1, followed by SD-Inpaint with a tampered area ratio of $s=0.7$. The experimental settings are the same except for the scheduler. Image generation and inversion use 50 steps; inversion follows the DDIM
trajectory.

\begin{table}[t]
    \centering
    \caption{Sensitivity to the generation sampling scheduler after
    SD-Inpaint ($s=0.7$). Bold denotes the best value in each column.}
    \label{tab:sampler_sensitivity}
    \small
    \setlength{\tabcolsep}{2.4pt}
    \begin{tabular}{lccccc}
        \toprule
        Sampler & BitAcc$\uparrow$ & IoU$\uparrow$ & F1$\uparrow$ & AUC$\uparrow$ & CLIPScore$\uparrow$ \\
        \midrule
        DDIM      & 0.9718 & 0.9622 & 0.9807 & 0.9969 & 0.3545 \\
        UniPC     & 0.9577 & 0.9525 & 0.9755 & 0.9939 & 0.3554 \\
        PNDM      & 0.9574 & 0.9532 & 0.9758 & 0.9944 & 0.3539 \\
        DPMSolver  & \textbf{0.9754} & \textbf{0.9641} & \textbf{0.9816} & \textbf{0.9971} & 0.3536 \\
        \bottomrule
    \end{tabular}
\end{table}

Table~\ref{tab:sampler_sensitivity} isolates the effect of the generation scheduler while keeping the prompts, inversion procedure, and editing configuration fixed. Across DDIM, UniPC, PNDM, and DPMSolver, performance remains stable: the ranges are 0.0180 for BitAcc, 0.0116 for IoU, 0.0061 for F1, and 0.0032 for pixel AUC. DPMSolver achieves the highest BitAcc, IoU, F1, and AUC, reaching 0.9754, 0.9641, 0.9816, and 0.9971, respectively, although its margins over the other schedulers are small. CLIPScore is similarly stable, varying only from 0.3536 to 0.3554. These results indicate that the proposed recovery and localization pipeline is not sensitive to the choice among the evaluated deterministic or multistep schedulers when the same DDIM inversion procedure is used. This comparison does not establish robustness to stochastic samplers or to sampling and inversion procedures with substantially different dynamics.

\paragraph{CFG Sensitivity}
To isolate the effect of CFG on SD2.1, we vary the generation CFG scale over
\(\{1.0,3.0,5.0,7.5,10.0,12.5\}\) while keeping all other factors fixed.
All settings use DPM-Solver for image generation and DDIM inversion,
both with 50 steps, followed by SD-Inpaint at $s=0.7$.
The inversion CFG scale remains fixed at 1. Thus, the rows in
Table~\ref{tab:cfg_sensitivity} differ only in the guidance applied during
image generation.

\begin{table}[t]
    \centering
    \caption{Sensitivity to the generation-time CFG scale after SD-Inpaint
    ($s=0.7$). Bold denotes the best
    value in each column.}
    \label{tab:cfg_sensitivity}
    \scriptsize
    \setlength{\tabcolsep}{2.4pt}
    \begin{tabular}{cccccc}
        \toprule
        CFG & BitAcc$\uparrow$ & IoU$\uparrow$ & F1$\uparrow$ & AUC$\uparrow$ & CLIPScore$\uparrow$ \\
        \midrule
        1.0  & \textbf{0.9873} & \textbf{0.9708} & \textbf{0.9852} & \textbf{0.9987} & 0.2662 \\
        3.0  & 0.9836 & 0.9691 & 0.9843 & 0.9982 & 0.3404 \\
        5.0  & 0.9802 & 0.9673 & 0.9833 & 0.9978 & 0.3492 \\
        7.5  & 0.9754 & 0.9641 & 0.9816 & 0.9971 & 0.3536 \\
        10.0 & 0.9702 & 0.9612 & 0.9801 & 0.9964 & \textbf{0.3554} \\
        12.5 & 0.9647 & 0.9568 & 0.9777 & 0.9950 & 0.3545 \\
        \bottomrule
    \end{tabular}
\end{table}

Table~\ref{tab:cfg_sensitivity} shows a consistent tradeoff between prompt
alignment and watermark recovery.
From CFG 1 to 7.5, CLIPScore rises substantially from 0.2662 to 0.3536, while
BitAcc, IoU, F1, and AUC decrease by only 0.0119, 0.0067, 0.0036, and
0.0016, respectively.
CLIPScore peaks at CFG 10 (0.3554) and then saturates, whereas recovery and localization continue to decline monotonically.  
Even at CFG 12.5, the method retains 0.9647 BitAcc, 0.9568 IoU, 0.9777 F1, and 0.9950
AUC. We therefore use CFG 7.5 as the default setting because it captures most of the observed gain in prompt alignment while maintaining 0.9754 BitAcc, 0.9641 IoU, 0.9816 F1, and 0.9971 pixel AUC. This conclusion is limited to the evaluated CFG range and the fixed generation and inversion configuration described above.

\subsection{{Verification by Negative Category}}
\label{app:negative_categories}

{Table~\ref{tab:negative_categories} complements Table~1
by evaluating each negative category separately. For each category, we
compute ROC-AUC using 500 positive and 500 negative scores per attack
and average over the nine attacks. Unwatermarked negatives use the corresponding unwatermarked
images. Wrong-message negatives retain the same watermarked
image and decoding settings but use an alternative message
generated for each sample. For Proposed, TAG-WM, and Gaussian
Shading, wrong-key negatives use a different verification key
generated for each sample. For these three methods, as well as
GenPTW, EditGuard, StableGuard, and OmniGuard, other-user
negatives are constructed by cyclically shifting the 500
watermarked images by one position relative to their
registered records.

For TreeRing and PAI, we use a fixed pair of keys \(A\) and
\(B\) for each method and generate the corresponding
watermarked images \(I_A\) and \(I_B\) using the same prompt.
Given the positive pair \((I_A,A)\), the wrong-key and
other-user negatives are \((I_A,B)\) and \((I_B,A)\),
respectively. The direction of key mismatching is fixed
across all samples.}

\begin{table*}[!t]
    \centering
    \caption{{Mean ROC-AUC (\%) by negative category.
    Bold and underlined values indicate the best and second-best results
    in each column, respectively. A dash indicates an inapplicable category.}}
    \label{tab:negative_categories}
    \small
    \setlength{\tabcolsep}{6pt}
    \renewcommand{\arraystretch}{1.08}
    {
    \begin{tabular}{lcccc}
        \toprule
        Method & Unwatermarked & Wrong key & Wrong message & Other user \\
        \midrule
        \textbf{Proposed}         & \textbf{99.83}    & \textbf{99.84}    & \textbf{99.83}    & \textbf{99.85}    \\
        TAG-WM           & 98.97             & 98.91             & 98.93             & 98.92             \\
        Gaussian Shading & 99.08             & 99.02             & \underline{99.14} & 98.98             \\
        TreeRing        & 99.38             & 82.09             & --                & 93.56             \\
        GenPTW           & 94.83             & --                & 94.95             & 95.03             \\
        EditGuard        & 73.22             & --                & 73.36             & 72.33             \\
        PAI              & \underline{99.82} & \underline{99.73} & --                & \underline{99.74} \\
        StableGuard      & 69.77             & --                & 69.04             & 70.17             \\
        OmniGuard        & 99.20             & --                & 98.18             & 98.43             \\
        \bottomrule
    \end{tabular}}
\end{table*}

{Table~\ref{tab:guard_detection_quality} compares StableGuard and OmniGuard with Proposed under the pooled-negative detection and image quality protocol of Table~1. All three methods use DDIM for image generation. Image quality is evaluated on 1,000 images before attack.}

\begin{table*}[!t]
    \centering
    \caption{{Watermark detection and image quality on SD2.1. Clean and Attack Avg. report ROC-AUC and TPR (\%) at 0.1\% FPR. Attack Avg. is the mean over nine attacks. Bold and underlined values indicate the best and second-best results for Attack Avg. and image quality.}}
    \label{tab:guard_detection_quality}
    \small
    {\begin{tabular}{lccccc}
        \toprule
        Method & Clean$\uparrow$ & Attack Avg.$\uparrow$ & FID$\downarrow$ & CLIPScore$\uparrow$ & LPIPS$\downarrow$ \\
        \midrule
        StableGuard & 0.99 / 67.6 & 0.6966 / 4.38 & \textbf{70.53} & 0.3507 & \underline{0.0667} \\
        OmniGuard   & 1.00 / 100.0 & \underline{0.9860 / 85.18} & 71.68 & \underline{0.3528} & \textbf{0.0028} \\
        Proposed    & 1.00 / 100.0 & \textbf{0.9984 / 95.71} & \underline{71.23} & \textbf{0.3547} & 0.7523 \\
        \bottomrule
    \end{tabular}}
\end{table*}

\subsection{{Additional Joint-Task Baselines}}
\label{app:additional_baselines}

{We compare StableGuard, OmniGuard, and Proposed (TA) using the four editors, tampered-area ratios, and metrics of Table~2 in the main paper. The native payload lengths are 48, 100, and 256 bits, respectively. StableGuard is evaluated at $512\times512$ using its public checkpoint trained at $256\times256$.}

\begin{table*}[!t]
\centering
\caption{{Tamper localization and payload recovery on SD2.1.}}
\label{tab:additional_baselines}
\footnotesize
\setlength{\tabcolsep}{1.8pt}
\renewcommand{\arraystretch}{1.00}
{
\begin{tabular}{@{}l*{8}{c}@{\hspace{0.8em}}*{8}{c}@{}}
\toprule
\textbf{Method}
& \multicolumn{4}{c}{\textbf{Clean}}
& \multicolumn{4}{c}{\textbf{Degraded}}
& \multicolumn{4}{c}{\textbf{Clean}}
& \multicolumn{4}{c}{\textbf{Degraded}} \\
\cmidrule(lr){2-5}\cmidrule(lr){6-9}
\cmidrule(lr){10-13}\cmidrule(l){14-17}
& \textbf{AUC} & \textbf{IoU} & \textbf{F1} & \textbf{BitAcc}
& \textbf{AUC} & \textbf{IoU} & \textbf{F1} & \textbf{BitAcc}
& \textbf{AUC} & \textbf{IoU} & \textbf{F1} & \textbf{BitAcc}
& \textbf{AUC} & \textbf{IoU} & \textbf{F1} & \textbf{BitAcc} \\
\midrule
& \multicolumn{8}{c}{\textbf{SD-Inpaint}}
& \multicolumn{8}{c}{\textbf{BrushNet}} \\
\cmidrule(lr){2-9}\cmidrule(l){10-17}
StableGuard
& 0.758 & \underline{0.518} & \underline{0.661} & 0.521
& \underline{0.714} & \underline{0.433} & \underline{0.560} & 0.517
& \underline{0.980} & \underline{0.820} & \underline{0.898} & 0.759
& \underline{0.772} & \underline{0.475} & \underline{0.588} & 0.613 \\
OmniGuard
& \underline{0.765} & 0.007 & 0.013 & \underline{0.841}
& 0.659 & 0.018 & 0.033 & \underline{0.791}
& 0.971 & 0.587 & 0.647 & \underline{0.854}
& 0.739 & 0.157 & 0.186 & \underline{0.807} \\
Proposed
& \textbf{0.997} & \textbf{0.944} & \textbf{0.971} & \textbf{0.995}
& \textbf{0.971} & \textbf{0.849} & \textbf{0.912} & \textbf{0.957}
& \textbf{0.999} & \textbf{0.961} & \textbf{0.980} & \textbf{0.995}
& \textbf{0.981} & \textbf{0.878} & \textbf{0.930} & \textbf{0.959} \\
\midrule
\textbf{Method}
& \multicolumn{8}{c}{\textbf{LaMA}}
& \multicolumn{8}{c}{\textbf{Splicing}} \\
\cmidrule(lr){2-9}\cmidrule(l){10-17}
StableGuard
& \underline{0.979} & \underline{0.802} & \underline{0.887} & 0.749
& 0.717 & \underline{0.367} & \underline{0.465} & 0.612
& 0.975 & \underline{0.799} & \underline{0.883} & 0.733
& \underline{0.769} & \underline{0.477} & \underline{0.593} & 0.610 \\
OmniGuard
& 0.931 & 0.213 & 0.290 & \underline{0.841}
& \underline{0.741} & 0.099 & 0.132 & \underline{0.798}
& \underline{0.983} & 0.695 & 0.768 & \underline{0.849}
& 0.733 & 0.171 & 0.198 & \underline{0.801} \\
Proposed
& \textbf{0.999} & \textbf{0.950} & \textbf{0.974} & \textbf{0.997}
& \textbf{0.973} & \textbf{0.857} & \textbf{0.916} & \textbf{0.964}
& \textbf{0.999} & \textbf{0.948} & \textbf{0.973} & \textbf{0.993}
& \textbf{0.981} & \textbf{0.872} & \textbf{0.927} & \textbf{0.954} \\
\bottomrule
\end{tabular}%
}
\end{table*}

\begin{table*}[!t]
\centering
\begin{minipage}[t]{0.518\textwidth}
\centering
\small
\caption{{Effect of the reference payload on tamper localization under editing-only conditions.}}
\label{tab:reference_payload}
{
\begin{tabular}{llccc}
\toprule
Branch & Reference payload & Pixel AUC $\uparrow$ & IoU $\uparrow$ & F1 $\uparrow$ \\
\midrule
{TF}
  & Provisionally decoded & 0.9964 & 0.9339 & 0.9652 \\
  & Ground truth          & 0.9968 & 0.9355 & 0.9661 \\
\midrule
{TA}
  & Provisionally decoded & 0.9983 & 0.9513 & 0.9749 \\
  & Ground truth          & 0.9984 & 0.9520 & 0.9752 \\
\bottomrule
\end{tabular}
}
\end{minipage}\hfill
\begin{minipage}[t]{0.426\textwidth}
\centering
\caption{{Watermark recovery, perceptual distance, and pixel-level FPR under removal attacks.}}
\label{tab:removal_attacks}
{\small
\setlength{\tabcolsep}{3pt}

\begin{tabular}{@{}lccc@{}}
\toprule
Attack & BitAcc (\%) $\uparrow$ & LPIPS $\downarrow$ & FPR (\%) $\downarrow$ \\
\midrule
None                  & 100.00 & 0.749 &  0.27 \\
IRA                   &  27.23 & 0.752 & 57.48 \\
UnMarker (restricted) &  99.99 & 0.749 &  5.82 \\
\bottomrule
\end{tabular}
}
\end{minipage}
\end{table*}

{The Proposed results in Tables S9 and S10 are taken from Tables 1 and 2 of the main paper, respectively. For image generation in Table S10, StableGuard and OmniGuard use DPM-Solver Multistep.}

{In Table~\ref{tab:guard_detection_quality}, Proposed achieves the highest attack-averaged ROC-AUC and TPR, while StableGuard has the lowest FID and OmniGuard the lowest paired LPIPS. The lower paired LPIPS values of StableGuard and OmniGuard are consistent with embedding after denoising, whereas Proposed modifies the initial latent before denoising. Table~\ref{tab:additional_baselines} shows that Proposed achieves the highest pixel AUC, IoU, F1, and BitAcc across all four editors under both clean and degraded conditions.}

\subsection{{Effect of Using the Ground-Truth Payload for Reference Reconstruction}}
\label{app:reference_payload}

{As shown in Table~\ref{tab:reference_payload}, using the ground-truth payload yields only small gains in pixel AUC, IoU, and F1 under editing-only conditions, with smaller gains for TA than for TF.}

\begin{table*}[!t]
\centering
\begin{minipage}[t]{0.475\textwidth}
\centering
\caption{{Cross-model transfer under editing-only conditions. All metrics are percentages.}}
\label{tab:cross_model_transfer}
{\begin{tabular}{lrrrr}
\toprule
Generative model & AUC $\uparrow$ & IoU $\uparrow$ & F1 $\uparrow$ & BitAcc $\uparrow$ \\
\midrule
SD3.5-Medium   & 99.69 & 96.50 & 98.16 & 99.93 \\
Qwen-Image 1.0 & 99.67 & 96.37 & 98.09 & 99.91 \\
\bottomrule
\end{tabular}}
\end{minipage}\hfill
\begin{minipage}[t]{0.473\textwidth}
    \centering
    \caption{{Localization performance under editing and
    degradation. All metrics are percentages.}}
    \label{tab:ablation_localizer_training}
    \small
    \setlength{\tabcolsep}{4pt}
    {
    \begin{tabular}{@{}llrrr@{}}
        \toprule
        Pipeline & Localizer & Pixel AUC $\uparrow$ & IoU $\uparrow$ & F1 $\uparrow$ \\
        \midrule
        {Proposed}
            & Original DVRD   & 91.703 & 73.286 & 83.642 \\
            & Fine-tuned DVRD & \textbf{97.391} & 83.419 & 90.206 \\
            & Full TA         & 97.233 & \textbf{85.522} & \textbf{91.495} \\
        \midrule
        {TAG-WM}
            & Original DVRD   & 89.439 & 73.627 & 83.833 \\
            & Fine-tuned DVRD & 96.736 & 82.890 & 90.001 \\
        \bottomrule
    \end{tabular}}
\end{minipage}
\end{table*}

\subsection{{Additional Watermark Removal Attacks}}
\label{app:removal_attacks}

{We evaluate two watermark removal attacks on the same 100 watermarked images: 50-step IRA~\cite{muller2025blackbox} and the 10-step low-frequency stage of UnMarker~\cite{kassis2025unmarker} without cropping. We report BitAcc after TA-guided decoding and compute LPIPS-Alex against paired unwatermarked images. Since no localized edit is applied, the pixel-level false-positive rate (FPR) is the fraction of pixels flagged by TA.}

{Table~\ref{tab:removal_attacks} shows that IRA reduces BitAcc to 27.23\%, while BitAcc remains at 99.99\% under the tested low-frequency-only UnMarker configuration.}

\subsection{{Transfer to Additional Generative Models}}
\label{app:cross_model_transfer}

{For each target model, we evaluate 200 watermarked images under SD-Inpaint, LaMA, and splicing at 30\% and 70\% edit areas, without post-editing degradation. We keep the FLUX-trained TA localizer and its threshold fixed and calibrate inversion-noise statistics for each target model. Results are averaged equally over the six editing conditions and the two frozen TA checkpoints. BitAcc is measured after rectified decoding.}

{As shown in Table~\ref{tab:cross_model_transfer}, the frozen TA localizer achieves a mean IoU above 96\% on both SD3.5-Medium and Qwen-Image 1.0, with final BitAcc above 99.9\% on both models.}

\subsection{{Localizer and Training Comparisons}}

{We compare the original and fine-tuned DVRD checkpoints
in both the proposed and TAG-WM pipelines. Both pipelines use the same
checkpoint for each DVRD variant and retain their native generation and
inversion procedures. We also evaluate Full TA in the proposed pipeline.
We average per-image localization metrics over 32 conditions spanning
four editors, two edit-area ratios, and four post-editing degradations,
with 400 images per condition. This localizer comparison uses Gaussian blur of radius 2 and JPEG quality 45, whereas Table~\ref{tab:core_ablation} uses radius 3 and quality 30.}

{Table~\ref{tab:ablation_localizer_training} shows that
fine-tuning DVRD improves all three metrics in both pipelines.
Within the proposed pipeline, Full TA achieves the highest IoU and F1,
while the fine-tuned DVRD yields a slightly higher pixel AUC.}

\section{Broader Impact}
\label{app:limitations}
Our decoder reconstructs the watermarked initial latent using deterministic
DDIM inversion~\cite{song2020denoising}. Consequently, the current pipeline
requires the generation trajectory to be sufficiently compatible with this
inversion process. Images generated with a standard stochastic DDPM
sampler are therefore outside the supported setting of the current verifier.
This constraint is shared by inversion-based generative watermarking methods:
Gaussian Shading limits generation to continuous-time ODE samplers compatible
with DDIM inversion~\cite{yang2024gaussianshading}, while TAG-WM notes that its
reliance on deterministic DDIM inversion limits compatibility with SDE
schedulers~\cite{chen2025tagwm}. Supporting stochastic samplers would require a
sampler-specific inversion method or additional trajectory information, which
we do not investigate.

\end{document}